%% file: main.tex
\documentclass[sigconf,nonacm]{acmart}

\usepackage{booktabs} % For formal tables
\usepackage[T1]{fontenc}
\usepackage[utf8]{inputenc}
\usepackage[T1]{fontenc}
\usepackage[british]{babel}
\usepackage{graphicx}
\usepackage{placeins}
\usepackage[dvipsnames,table]{xcolor}
\usepackage[capitalise]{cleveref}
\Crefname{section}{Section}{Sections}
\crefname{section}{Section}{Sections}
\usepackage{
  marginnote, % Improved margin notes
  environ,
  ragged2e,   % Justified text in the margin notes
  url,        % For typesetting URLs
  listings,   % Code formatting
  lipsum,
  booktabs,
  changepage,
  float,
  subcaption, % Sub-figures and sub-captions
  multirow    % Multi-row table cells
}

\usepackage{amsmath, amsfonts}
\usepackage{algorithm}
\usepackage{algpseudocode}
\usepackage{tikz}
\usetikzlibrary{arrows.meta, positioning, shapes.geometric, fit}
\usepackage{pgfplots}
\pgfplotsset{compat=1.18}

\lstnewenvironment{Code}[1][style=std]{\lstset{#1}}{}
\lstnewenvironment{Code_Numbered}[1][style=std,numbers=left]{\lstset{#1}}{}

\lstdefinestyle{std}{
  language=java,
  basicstyle=\small\tt\color{black},
  keywordstyle=\small\tt\bfseries,
  numberstyle=\footnotesize\sf\color{black},
  commentstyle=\small\color{black}\it,
  aboveskip=1ex,
  belowskip=1ex,
  tabsize=2,
  columns=fullflexible,
  xleftmargin=1ex,
  resetmargins=true,
  showstringspaces=false,
  morecomment=[l]{//},
  morecomment=[l]{--},
  morecomment=[s]{/*}{*/},
  escapeinside=@@,
  morekeywords={Frobies},
  moredelim=[is][\textit]{___}{___},
  moredelim=[is][\textbf]{__*}{*__},
  numberbychapter=true
}

\newcommand{\etal}{\emph{et~al.}}
\newcommand{\methodname}{StructSeqEmbed}

\usepackage{pifont}

\begin{document}
\title{Structure-Aware Retrieval of UML Sequence Diagrams via Family-Based Contrastive Fine-Tuning}
\author{Chenyang Wang}
\authornote{Chenyang Wang and Niyati Jawariya were at Ericsson when this work was carried out.}
\affiliation{%
  \institution{Ericsson R\&D}
  \country{Sweden}
}
\author{Niyati Jawariya}
\authornotemark[2]
\affiliation{%
  \institution{Ericsson R\&D}
  \city{Bangalore}
  \country{India}
}
\author{Joseph Isaac}
\affiliation{%
  \institution{Ericsson R\&D}
  \city{Bangalore}
  \country{India}
}
\author{Sujoy Roychowdhury}
\affiliation{%
  \institution{Ericsson R\&D}
  \city{Bangalore}
  \country{India}
}
\renewcommand{\shortauthors}{Wang et al.}

\begin{abstract}
  Structured diagrams such as UML sequence diagrams are a key medium for representing process logic in technical and telecom documentation, with diagram retrieval from large corpora a recurring industrial task.
  Modern multi-vector vision--language retrievers achieve strong performance on document benchmarks but exhibit a specific failure on sequence diagrams: they are dominated by node-label text and nearly blind to edge topology.
  We address this with \methodname{} by a custom fine tuning of different embedding models. The method combines three components: (1)~training families where anchor diagrams are paired with structurally perturbed variants under graph-edit-distance control, with hard-negative sampling to maintain informative contrast; (2)~a three-term objective combining cross-modal alignment, intra-family contrastive loss, and a floor hinge preventing family collapse; and (3)~two independent LoRA adapters on the language model and final vision blocks, with remaining weights frozen.
  On a PlantUML sequence-diagram benchmark with structural distractors, \methodname{} makes marked improvement in MRR over publicly available variants of the same embedding, 
  while retaining near-perfect performance on distractor-free retrieval. 
\end{abstract}

%
% The code below should be generated by the tool at
% http://dl.acm.org/ccs.cfm
% Please copy and paste the code instead of the example below.
%




\maketitle

\section{Introduction}\label{cha:Introduction}

Structured diagrams such as Unified Modeling Language (UML) sequence
diagrams and flowcharts are a key medium for representing process logic in
technical and telecom documentation~\cite{soman2025graphbasedapproachmultimodalquestion,ranjani2025measuring}.
In industrial settings these diagrams are routinely embedded as raster
images within larger text documents, and locating a specific diagram in a
corpus of thousands is the first step of almost every downstream task,
from answering a support engineer's question to assembling a regression
test suite. A retrieval system that matches text without
encoding the image or running optical character recognition over it,
cannot reach the content of a rendered diagram at all, the diagram is
opaque to a keyword index, and the surrounding prose is at best an
indirect proxy for what the diagram actually depicts. Modern retrieval
systems
sidestep this by mapping queries and documents into a shared vector space,
so that the search reduces to a nearest-neighbour query on the embeddings
of both. The retrieval problem is then displaced into the encoder: how
faithfully it projects visual content into the embedding space
determines whether a structurally specific query can find its semantic match. 

\begin{figure*}[t!]
  \centering
  \includegraphics[width=0.85\linewidth]{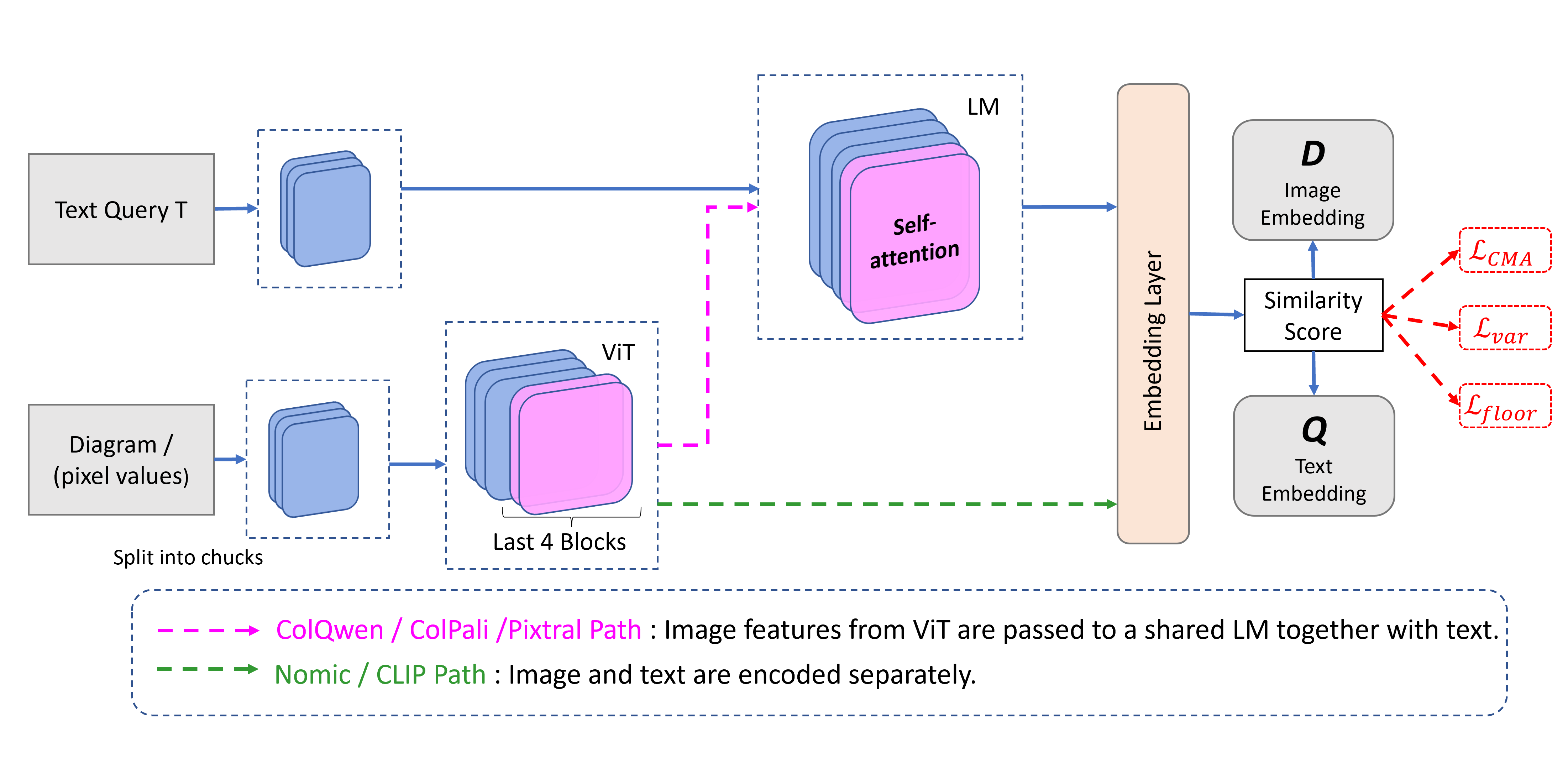}
  \caption[Training pipeline of \protect\methodname{}.]{Training pipeline of \methodname{}
  % , reflecting the single-tower architecture of ColQwen2.5.
    % The diagram image $I$ is
    % split into patches and embedded by the vision encoder. The
    % vision-encoder blocks are numbered $0$--$31$ in their pretrained
    % forward order; the first 28 blocks (blue) are frozen, and the last
    % four blocks (red) carry an independent LoRA adapter that is the
    % only modification on the vision side. The resulting visual tokens
    % are mapped through a frozen linear projection into the
    % language-model embedding space and concatenated with the
    % text-token embeddings of the query~$T$, forming the joint
    % input-embedding sequence consumed by the language model.
    % The language model (red, LoRA-adapted self-attention) performs
    % joint self-attention over the combined text--image sequence; a
    % frozen ColBERT-style projection head then maps each output position
    % to an $L_2$-normalised $d$-dimensional token vector. The text-token
    % positions of this output yield the multi-vector query
    % embedding~$\mathbf{Q}$, and the image-token positions yield the
    % multi-vector document embedding~$\mathbf{D}$. MaxSim
    % (\cref{eq:maxsim}) is a similarity score computed from $\mathbf{Q}$
    % and $\mathbf{D}$, not a layer of the network; 
    In the figure the
    dashed red arrows from $\mathbf{Q}$ and $\mathbf{D}$ to the Similarity score
    block indicate this scoring step rather than a forward
    activation. The three loss components $\mathcal{L}_\text{CMA}$,
    $\mathcal{L}_\text{var}$, and $\mathcal{L}_\text{floor}$
    (\cref{eq:total}) are all computed from MaxSim/Cosine similarity scores and propagate
    gradients back only through the two LoRA-adapted regions. Pink
    modules are trainable LoRA adapters; blue modules are frozen.
  }\label{fig:pipeline}
\end{figure*}

% A particularly successful family of such encoders,
% multi-vector retrievers in the style of
% ColPali~\cite{faysse2025colpaliefficientdocumentretrieval} and its
% successor ColQwen2.5, represents each query and document not as a single
% vector but as a sequence of token-level vectors, scoring pairs by summing
% the best per-query-token match against the document's tokens. 
% SRC: Removed above line because we do not limit to ColQwen but also very strong statement without citations.
% The
% fine-grained token-to-token signal gives them a substantial edge over
% single-vector retrievers on document benchmarks, and makes them the
% natural starting point for a diagram-aware retriever. % SRC: Removed this line as it is very broad, is not supported by citations and conflicts with our CLIP-ViT experiments.

% The starting point is also where the limitation appears. 
We observe a
specific failure mode in modern vision--language retrievers
when applied to sequence diagrams: a pronounced bias toward
\emph{lexical surface features}, specifically the text content recoverable from a
rendered image, such as participant labels and message names,
at the expense of the diagram's relational topology. Concretely, the
off-the-shelf embeddings attend strongly to which words are
present in a diagram and barely at all to how those words are connected;
two diagrams that share node labels but encode entirely different message
flows collapse to near-identical positions in the embedding space.
\Cref{fig:gap_histogram} makes this
quantitative: the retriever's response to masking a node label is large
and consistent across the corpus, while its response to deleting an edge
of the same graph-edit distance is concentrated near zero.
This is the behaviour we informally call \emph{OCR-dominant}: the model
behaves as if it were reading the diagram for its visible text rather
than understanding its graph structure.

%% CONDENSATION COMMENT 9: Introduction - removed redundant sentence about visual encoder learning general spatial structure.
%% This detail is already implied by "they know that a shape contains another, or that two objects are aligned".

The shortcoming is not incidental. While modern visual encoders learn general spatial structure during pretraining, the precise edge topology of a directed graph, which is what a sequence diagram represents, is a different kind of signal that contrastive image--text pretraining does not supervise explicitly. We propose to close this gap with targeted fine-tuning. We design a custom two-stage Low Rank Domain Adaptation (LoRA) strategy with specific losses introduced to overcome this OCR-dominant behaviour and make the model be aware of the image topology. Figure \ref{fig:pipeline} is the overall schematic for our training pipeline.

Our \textbf{core contributions} are
\begin{itemize}
    \item We create a custom hierarchy called \emph{families} where each family contains an anchor image with several structurally perturbed variants e.g. edge removal, node permutation etc.
    \item We fine-tune an encode on the distinction between structurally different diagrams sharing visible text by using a custom hard-negative sampling
    \item We expand standard InfoNCE~\cite{rusak2025infonceidentifyinggaptheory} based contrastive learning with two additional losses to rank in an retrieval the anchor above the variants within the family and to have the ones from other families lower than variants of the same family
    \item We fine-tune two independent LoRA~\cite{hu2021loralowrankadaptationlarge} adaptors : one on the language model’s self-attention and one on the final blocks of
    the vision encoder to control both modalities of a cross-modal retrieval.
\end{itemize}

\section{Related Work}\label{cha:RelatedWork}

\input{texFiles/topHistogram}

Early efforts on UML diagram understanding framed the task as a classical image-analysis problem. \cite{CHEN2022111431} apply a rectangle-clustering pipeline based on grayscale conversion, Gaussian sharpening, dilation, and erosion to recognise classes and their relationships in UML class diagrams. More complex diagrams like sequence diagrams do not work well are difficult to process by these techniques. Prior work~\cite{app11094267} looks at diagram type classification rather than semantic extraction~\cite{app11094267}.

% While effective on the relatively static layout of class diagrams, such pipelines struggle to capture the relative spatial arrangement and dependency structure across an entire diagram. Sequence diagrams, which interleave perpendicular lifelines and message arrows with temporal ordering and combined fragments such as \textit{loop}, \textit{alt}, and \textit{opt}, exacerbate these difficulties. As a result, most prior work on sequence diagrams stops at diagram-type classification rather than semantic extraction~\cite{app11094267}. Our work departs from this regime entirely: rather than parsing diagrams into symbolic primitives, we operate directly on the rendered image, and our object of study is the behaviour of a learned vision--language encoder when it projects such images into a shared text--image embedding space.

% \subsection{Graph-Based Representations and Embeddings of Diagrams}
% \label{sec:rw_graph}
A second line of work treats diagrams as graphs and lifts them directly into vector spaces. \cite{Jamieson2024} demonstrate the feasibility of graph embeddings for downstream reasoning and retrieval over structurally encoded data. \cite{soman2025graphbasedapproachmultimodalquestion} converts flowcharts to graphs using LLMs for retrieval. The principal limitation of such pipelines is their dependence on a faithful image-to-graph extractor and is challenging for sequence diagrams\cite{ranjani2025measuring}.

% Building on this, \cite{soman2025graphbasedapproachmultimodalquestion} convert flowchart images into structured JSON via a fine-tuned Qwen2-VL, then encode the JSON with a text embedding model and ingest it into a vector store; they evaluate three chunking strategies (per-node, all-nodes-as-one-chunk, and whole-graph-as-one-chunk) and retrieve the top-$k$ chunks at inference time.
%% COMMENTED OUT FOR CONDENSATION:
%% and at inference time retrieve the top-$k$ chunks for a given natural-language query (for example, ``a client requests authentication from a gateway, which forwards the request to an identity provider'').
% The principal limitation of such pipelines is their dependence on a faithful image-to-graph extractor, which itself becomes a bottleneck whenever the source diagram is dense, noisy, or scanned. Our approach shifts this dependency: instead of relying on an explicit image-to-graph stage, we rely on the visual encoder to itself differentiate structurally distinct diagrams within its embedding space.

% \subsection{VLM-Based Direct Diagram Understanding}
% \label{sec:rw_vlm}
A more recent line of research bypasses graph extraction altogether and embeds rendered diagram images using vision--language models. \cite{BATES2025100660} demonstrate zero-shot UML generation from images using GPT-4V and Gemini, with PlantUML as the target textual representation. \cite{conrardy2024imageumlresultsimage} fine-tune LLaVA-1.5 via LoRA to reconstruct PlantUML source code from images.
% , reporting a BLEU score of $0.779$ and an SSIM of $0.942$ on sequence diagrams. 
These results establish that under sufficient task-specific supervision a VLM can recover a UML diagram's content faithfully enough to regenerate its source, indicating that the diagram is encoded internally in a usable form. But such techniques have limited use in retrieval tasks.

Retrieval architectures differ in how much of the query-document interaction they preserve. Single-vector \emph{dense} retrievers compress each query and each document into one embedding and score a pair with a single dot product; this is fast and storage-cheap but discards any fine-grained correspondence between individual query terms and individual document regions. \emph{Late-interaction} models, introduced by ColBERT~\cite{khattab2020colbertefficienteffectivepassage}, instead keep one embedding per token on both sides and score a pair by summing, over query tokens, the maximum similarity to any document token, known as the MaxSim operator. 
% This approach recovers much of the expressiveness of a full cross-encoder while still allowing document embeddings to be pre-computed and indexed offline, and it consistently outperforms single-vector retrieval on passage benchmarks. 
The principal cost is storage, since one vector per token inflates the index by an order of magnitude; ColBERTv2~\cite{santhanam2022colbertv2} reduces this with residual compression and a denoised supervision strategy, making late interaction practical at scale. ColPali~\cite{faysse2025colpaliefficientdocumentretrieval} carries the paradigm into the visual domain by embedding rendered pages as grids of patch tokens and applying MaxSim between query-text tokens and image-patch tokens directly. 
Its successor ColQwen2.5 swaps in a Qwen2.5-VL encoder but keeps the same token-level scoring. 
% both reach state-of-the-art performance on document and visual retrieval benchmarks without any intermediate text or graph extraction. 
Yet evaluation work has exposed a fundamental blind spot in the underlying VLM encoders. \cite{rahmanzadehgervi2025visionlanguagemodelsblind} show that VLMs struggle with tasks requiring precise spatial reasoning. \cite{ouyang2026benchmarkingevaluatingvlmssoftware} report that GPT-4o and Gemini~1.5~Pro perform poorly on basic line and shape recognition. 
Their SADU benchmark finds that frontier VLMs exhibit pronounced difficulties with structural questions about edges and message ordering in architectural diagrams.

% Noted on the \cite{} CS convention. Ready for the next snippet.

Recent work~\cite{Sasaki_2025} identifies this issue and proposes a CLIP-based contrastive scheme that leverages structurally varied synthetic variants of simple flowcharts. That study is limited to flowcharts with small node counts. The retrieval and understanding of sequence diagrams, which encode richer relational structure and explicit temporal dynamics, remains largely unaddressed in the extant literature.

\section{Methodology}
\label{cha:method}

% Building on the failure mode characterised in
% \cref{cha:Introduction}, we develop a fine-tuned
% variant of different embeddings 
% to acquire structural sensitivity without eroding the pretrained
% backbone's general retrieval competence. By structural sensitivity we
% mean the ability to distinguish diagrams that share node labels but
% differ in edge topology. The retrieval task is to match a
% natural-language query~$T$ describing a UML sequence diagram against a
% corpus of rendered diagrams, in the presence of \emph{distractors}
% (other diagrams that share node labels with the correct answer but
% encode a different message flow, so a purely lexical retriever cannot
% disambiguate them).

We define \emph{distractors} as sequence diagram variants that share node labels but encode a different message flow. Our training methodology fine-tunes embedding models to retrieve a specific diagram from a corpus, given a natural-language query generated from it, even in the presence of distractors.

% Our training data is built from the public PlantUML
% sequence-diagram corpus released by~\cite{BATES2025100660}, organised
% into \emph{families}: each family pairs an anchor diagram with several
% structurally perturbed variants generated under precise graph-edit
% distance control (\cref{sec:prelim}). Throughout this chapter we use a
% single running family as a worked example: \cref{fig:family_example}
% shows the anchor and its four structural variants. At training time the
% three structurally perturbed variants of an anchor act as \emph{hard
%   negatives} (images that the model would otherwise rank close to the
% anchor despite not being the correct answer), and the gradient signal
% pushes the anchor's similarity score above those of the variants, so the
% anchor is ranked before them at retrieval time.
% The remainder of this chapter develops the method top-down.
% \Cref{sec:prelim} introduces the family structure, the multi-vector
% similarity ColQwen2.5 inherits from ColBERT, the empirical motivation
% for our intervention, and the dual-adapter overview of the trained
% model.
% \Cref{sec:lora} describes the two LoRA adapters that supply the
% trainable capacity.
% \Cref{sec:objective} presents the three-component training objective.
% \Cref{sec:hn} describes how training batches are filled with hard
% negatives.
% \Cref{sec:hpo} describes how the free constants of the objective and
% adapters are selected by hyperparameter search.

\subsection{Data Preparation}\label{sec:prelim}

\begin{figure*}[t!]
  \centering
  \includegraphics[width=0.7\linewidth]{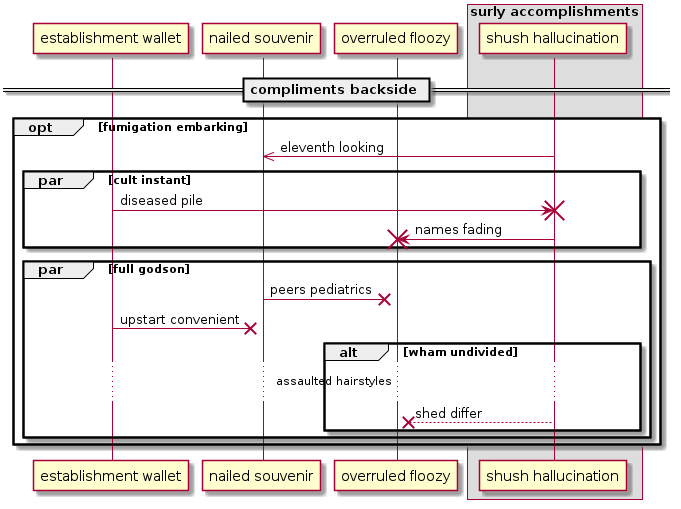}
  \caption[Example anchor image]{An example anchor image from public dataset~\cite{BATES2025100660}. Refer to \cref{app:family} for the corresponding PlantUML source and examples of variants.}
  \label{fig:family_example}
\end{figure*}

The training corpus is organised into \emph{families}, each consisting of an anchor diagram $I_\text{orig}^{(i)}$, a text query $T^{(i)}$, and four structural variants: \textit{node\_mask} (one label masked), \textit{edge\_delete} (one edge removed), \textit{random\_nodes} (labels permuted), and \textit{random\_edge} (edges rewired). \Cref{fig:family_example} shows an example family. The \textit{node\_mask} variant serves solely as a control for structural-sensitivity analysis, while the other three act as hard negatives during training.

The base encoder $f_\Theta$ is a vision--language model that maps text queries $\mathbf{Q}^{(i)} \in \mathbb{R}^{m_i \times d}$ and diagram images $\mathbf{D} \in \mathbb{R}^{n \times d}$ into a shared token-level embedding space. We score pairs using the MaxSim operator:
\begin{equation}
  s(\mathbf{Q}^{(i)}, \mathbf{D}) \triangleq \text{MaxSim}(\mathbf{Q}^{(i)}, \mathbf{D})
  = \frac{1}{m_i} \sum_{p=1}^{m_i} \max_{q=1}^{n}\, \mathbf{Q}^{(i)}_p \cdot \mathbf{D}_q.
  \label{eq:maxsim}
\end{equation}

To quantify the baseline's structural sensitivity, we define the similarity gaps between the anchor and two variants:
\begin{align}
  \Delta_\text{node}^{(i)} & =
  s\bigl(\mathbf{Q}^{(i)}, \mathbf{D}_\text{orig}^{(i)}\bigr) -
  s\bigl(\mathbf{Q}^{(i)}, \mathbf{D}_\text{node\_mask}^{(i)}\bigr), \label{eq:delta_node} \\
  \Delta_\text{edge}^{(i)} & =
  s\bigl(\mathbf{Q}^{(i)}, \mathbf{D}_\text{orig}^{(i)}\bigr) -
  s\bigl(\mathbf{Q}^{(i)}, \mathbf{D}_\text{ed}^{(i)}\bigr). \label{eq:delta_edge}
\end{align}

Evaluating the baseline over $8{,}058$ families (\cref{fig:gap_histogram}) reveals an OCR-dominant behaviour: $\Delta_\text{node}^{(i)} > \Delta_\text{edge}^{(i)}$, indicating the model responds strongly to textual changes but ignores topological edits.

To address this, we use Low-Rank Adaptation (LoRA)~\cite{hu2021loralowrankadaptationlarge} to selectively modify the pretrained representation. We apply this intervention to the language model's self-attention projections and the final four blocks of the vision encoder (\cref{sec:lora}).

\subsection{Dual LoRA Adaptation}
\label{sec:lora}

\Cref{fig:pipeline} illustrates the training loop. At each step, text queries are encoded, followed by all variant images in a batched forward pass. Three loss components are then computed: $\mathcal{L}_\text{CMA}$ aligns each query with its anchor diagram against other-family distractors; $\mathcal{L}_\text{var}$ enforces intra-family structural ordering, ranking the anchor above its three structural variants; and $\mathcal{L}_\text{floor}$ prevents families from collapsing below the inter-family similarity floor. All components are computed from MaxSim/Cosine scores, matching inference-time scoring. 
% \Cref{sec:lora} describes the adapters; \cref{sec:objective} develops the loss components in detail.

% =============================================================================
% \subsection{Dual LoRA Adaptation}
% \label{sec:lora}
% =============================================================================

We use two independent LoRA adaptors: one inside the language model,
one inside the vision encoder.
% so that the failure each adapter fixes
% lives within the locus it modifies. 
The implementation uses
Parameter-Efficient Fine-Tuning (PEFT)~\cite{han2024parameter} to manage the two adapters as
separately addressable parameter groups: each can be turned on or
off at inference time without affecting the other.
% which is the
% property that lets our ablation in \cref{sec:ablation} isolate the
% contribution of each site independently of the loss formulation.
Everything outside these two adapters is kept frozen.

We apply language-model adapters to the query, key, value, and output projections in every self-attention layer (\cref{fig:pipeline}). This minimal intervention enables text tokens to attend to newly exposed visual features layer by layer. 
% Empirically, the trained LoRA matrices vary smoothly across the stack, with the largest updates near the middle layers. 
For the vision encoder, we adapt the fused QKV projection in only the final four blocks to learn attention patterns that resolve edge topology. Limiting adaptation to these later preserves  pretrained visual features. Both adapters share the same rank $r$ and scaling $\alpha_\text{lora}$ to prevent the gradient reaching the vision side from collapsing relative to the language side.
We freeze all parameters outside the two adapters, including the remaining vision blocks, language-model feed-forward layers, and the projection head. 
% The trainable parameter set is thus $\Theta = \Theta_\text{lm} \cup \Theta_\text{vis}$. 
% Both adapters are trained simultaneously, but their architectural separability allows us to ablate each site in isolation during inference (\cref{sec:ablation}).

% \subsubsection*{Frozen Parameters}

% Everything outside the two adapters is frozen: the remaining vision
% blocks (all but the last four), every feed-forward layer of the
% language model, and the ColBERT-style projection head that produces
% the final token vectors.
% These parameters carry the pretrained representation that earned
% ColQwen2.5 its standing as a strong off-the-shelf retriever, and we
% do not want to overwrite that representation from the
% ${\sim}1{,}700$-family training corpus. The trainable parameter set is
% therefore $\Theta = \Theta_\text{lm} \cup \Theta_\text{vis}$, where
% $\Theta_\text{lm}$ contains the LoRA matrices for the language-model
% self-attention projections and $\Theta_\text{vis}$ contains those for
% the four adapted vision blocks. Both are activated simultaneously at
% training time; their separability at inference time is what we
% exploit to ablate each site in isolation
% (\cref{sec:ablation}).

% =============================================================================
\subsection{Training Objective}
\label{sec:objective}
% =============================================================================

We train \methodname{} against a composite objective with three
ingredients, each addressing one of the failures the OCR-dominant
baseline exhibits. The cross-modal alignment term,
$\mathcal{L}_\text{CMA}$, supplies the standard signal that aligns a
text query with its corresponding image while pushing the embeddings
of unrelated diagrams apart.
% without it the multi-vector encoder
% would lose the cross-modal correspondence it inherits from
% pretraining. 
The intra-family variant term, $\mathcal{L}_\text{var}$,
supplies the topological signal: for each family, it ranks the anchor
above its three structural variants, and is the only term whose
gradient distinguishes diagrams that share node labels but differ in
edge topology. The floor-hinge term, $\mathcal{L}_\text{floor}$,
prevents an entire family from sliding below the similarity floor set
by unrelated diagrams; without it, the intra-family ordering enforced
by $\mathcal{L}_\text{var}$ can be satisfied at any absolute
similarity level, including levels at which the family is
indistinguishable from random other-family diagrams. The three terms
are summed with effective weights $\beta_\text{eff}$ and
$\gamma_\text{eff}$,
\begin{equation}
  \mathcal{L}_\text{total}
  = \mathcal{L}_\text{CMA}
  + \beta_\text{eff}\,\mathcal{L}_\text{var}
  + \gamma_\text{eff}\,\mathcal{L}_\text{floor},
  \label{eq:total}
\end{equation}
where both structural weights are linearly ramped from zero over the
first fraction~$\alpha$ of training:
\begin{equation}
  \beta_\text{eff}(t) = \beta \cdot \rho(t), \quad
  \gamma_\text{eff}(t) = \gamma \cdot \rho(t), \quad
  \rho(t) = \min\!\left(\frac{t}{\alpha T},\, 1\right),
  \label{eq:ramp}
\end{equation}
with $t$ the current step and $T$ the total number of steps. The base
weights $\beta$ and $\gamma$ and the warm-up fraction~$\alpha$ are
selected by hyperparameter tuning. We use AdamW optimizer~\cite{loshchilov2017decoupled} for the training.

The ramp implements a curriculum over the loss
itself~\cite{bengio2009curriculum}: instead of presenting the full
objective from the first step, we expose the model to the easier
cross-modal alignment task first and switch on the harder structural
constraints only once that alignment is in place. 

% I have stripped this down to the bare mathematical definitions, the loss functions, and their immediate variable declarations. All pedagogical explanations of softmax mechanics, why hinge losses are used, and gradient directions have been removed, saving immense space while retaining total mathematical rigor.

\textbf{Cross-Modal Alignment} ($\mathcal{L}_\text{CMA}$).
$\mathcal{L}_\text{CMA}$ aligns text and image embeddings of the same family using a bidirectional InfoNCE loss~\cite{oord2019representationlearningcontrastivepredictive}. Structural variants are explicitly excluded from the negative pool. Let $s_{i,j} = \text{MaxSim}(\mathbf{Q}_i, \mathbf{D}_j)$ (for single-vector embeddings cosine similarity) denote the score between query $i$ and anchor image $j$ in a global batch of size $N$. The loss is:
\begin{equation}
  \mathcal{L}_\text{CMA}
    = \frac{1}{2}\Bigl(\mathcal{L}_\text{t2i} + \mathcal{L}_\text{i2t}\Bigr),
  \label{eq:cma}
\end{equation}
where
% \begin{align}
%   \mathcal{L}_\text{t2i}
%     &= \frac{1}{N}\sum_{i=1}^{N}
%        \left[
%          -\frac{s_{i,\,i}}{\tau_\text{cma}}
%          + \log \sum_{j=1}^{N} \exp\!\left(\frac{s_{i,j}}{\tau_\text{cma}}\right)
%        \right], \label{eq:cma_t2i} \\
%   \mathcal{L}_\text{i2t}
%     &= \frac{1}{N}\sum_{i=1}^{N}
%        \left[
%          -\frac{s_{i,\,i}}{\tau_\text{cma}}
%          + \log \sum_{k=1}^{N} \exp\!\left(\frac{s_{k,\,i}}{\tau_\text{cma}}\right)
%        \right], \label{eq:cma_i2t}
% \end{align}
\begin{align}
  \mathcal{L}_\text{t2i}
    &= -\frac{1}{N}\sum_{i=1}^{N}
       \log \frac{\exp\!\left(\frac{s_{i,\,i}}{\tau_\text{cma}}\right)}{\sum_{j=1}^{N} \exp\!\left(\frac{s_{i,j}}{\tau_\text{cma}}\right)}, \label{eq:cma_t2i} \\
  \mathcal{L}_\text{i2t}
    &= -\frac{1}{N}\sum_{i=1}^{N}
       \log \frac{\exp\!\left(\frac{s_{i,\,i}}{\tau_\text{cma}}\right)}{\sum_{j=1}^{N} \exp\!\left(\frac{s_{j,\,i}}{\tau_\text{cma}}\right)}, \label{eq:cma_i2t}
\end{align}
and $\tau_\text{cma}$ is the temperature.

\textbf{Variant InfoNCE} ($\mathcal{L}_\text{var}$).
$\mathcal{L}_\text{var}$ provides the topological signal by ranking the anchor above its three structural variants (\textit{edge\_delete}, \textit{random\_nodes}, \textit{random\_edge}). Let
\begin{equation}
  v^{(i)}_k = s\!\left(\mathbf{Q}^{(i)},\, \mathbf{D}^{(i)}_k\right),
  \quad k \in \{\text{orig},\, \text{ed},\, \text{rn},\, \text{re}\},
  \label{eq:var_scores}
\end{equation}
be the four per-family scores. Over $B$ valid families, with $\tau_\text{var}$ as the variant temperature, the loss is:
% \begin{equation}
%   \mathcal{L}_\text{var}
%     = \frac{1}{B}\sum_{i=1}^{B}
%       \left[
%         -\frac{v^{(i)}_\text{orig}}{\tau_\text{var}}
%         + \log \sum_{k} \exp\!\left(\frac{v^{(i)}_k}{\tau_\text{var}}\right)
%       \right],
%   \label{eq:var}
% \end{equation}
\begin{equation}
  \mathcal{L}_\text{var}
    = -\frac{1}{B}\sum_{i=1}^{B}
      \log \frac{\exp\!\left(\frac{v^{(i)}_\text{orig}}{\tau_\text{var}}\right)}{\sum_{k} \exp\!\left(\frac{v^{(i)}_k}{\tau_\text{var}}\right)},
  \label{eq:var}
\end{equation}
% where $\tau_\text{var}$ is the variant temperature.

\textbf{Floor Hinge} ($\mathcal{L}_\text{floor}$).
$\mathcal{L}_\text{floor}$ ensures intra-family scores do not collapse below inter-family distractor scores. We define the strongest out-of-family distractor score for family $i$ as:
\begin{equation}
  c^{(i)} = \max_{j:\, \mathbf{D}_j \notin \mathcal{F}^{(i)}}
             s\!\left(\mathbf{Q}^{(i)},\, \mathbf{D}_j\right).
  \label{eq:inter}
\end{equation}
The hinge loss enforces that the anchor and the worst of the three variants clear this floor by margins $\delta_\text{orig}$ and $\delta_\text{var}$ respectively:
\begin{equation}
\resizebox{0.97\hsize}{!}{%
  $\mathcal{L}_\text{floor}
    = \frac{1}{B}\sum_{i=1}^{B}
      \Bigl[
        \max\!\bigl(0,\; c^{(i)} + \delta_\text{orig} - v^{(i)}_\text{orig}\bigr)
        +
        \max\!\Bigl(0,\; c^{(i)} + \delta_\text{var}
          - \min_{k \in \{\text{ed},\text{rn},\text{re}\}} v^{(i)}_k\Bigr)
      \Bigr]$% 
  \label{eq:floor}
}
\end{equation}

We use a hard-negative batch sampler that fills a fraction $\pi_\text{hn}$ of each batch with hard negatives sourced from the top-10 confusion list of the un-tuned baseline. If an anchor's confusion list is exhausted, we fall back to drawing the nearest structural neighbour based on path-prefix distance in the dataset's hierarchical identifier scheme.

We select hyperparameters jointly using Optuna~\cite{akiba2019optuna} with a Tree-structured Parzen Estimator~\cite{bergstra2011hyperparameter}. Each trial is scored on the validation split using a composite retrieval metric, $R_\Delta@5$, designed to reward anchor recall while strictly penalizing distractor contamination:
\begin{equation}
  R_\Delta@5 = R@5 - R_\text{others}@5 + R@1,
  \label{eq:rdelta}
\end{equation}
where $R_\text{others}@5$ is the fraction of queries whose top five contains at least one image from a different family.

\begin{table*}
\centering
\caption{Models used in this work with parameter counts, HuggingFace identifiers, and references.}
\label{tab:models}
\resizebox{\textwidth}{!}{%
\begin{tabular}{lllrl}
\toprule
\textbf{Model} & \textbf{Backbone} & \textbf{Params} & \textbf{HuggingFace} & \textbf{Reference} \\
\midrule

ColPali v1.3
& SigLIP + Gemma-3B
& 2.96B
& \href{https://huggingface.co/vidore/colpali-v1.3}{\texttt{vidore/colpali-v1.3}}
& \cite{faysse2024colpali} \\

ColQwen2.5-base
& Qwen2.5-VL-3B
& 3.75B
& \href{https://huggingface.co/vidore/colqwen2.5-base}{\texttt{vidore/colqwen2.5-base}}
& \cite{faysse2024colpali} \\

ColQwen2.5-v0.2
& Qwen2.5-VL-3B
& 3.81B
& \href{https://huggingface.co/vidore/colqwen2.5-v0.2}{\texttt{vidore/colqwen2.5-v0.2}}
& \cite{faysse2024colpali} \\

CLIP ViT-L/14
& ViT-L + Text Transformer
& 428M
& \href{https://huggingface.co/openai/clip-vit-large-patch14}{\texttt{openai/clip-vit-large-patch14}}
& \cite{radford2021clip} \\

\multirow{2}{*}{Nomic Embed v1.5}
& Text encoder (NomicBERT v1.5)
& 137M
& \href{https://huggingface.co/nomic-ai/nomic-embed-text-v1.5}{\texttt{nomic-ai/nomic-embed-text-v1.5}}
& \cite{nussbaum2024nomic} \\

& Vision encoder (ViT)
& 93M
& \href{https://huggingface.co/nomic-ai/nomic-embed-vision-v1.5}{\texttt{nomic-ai/nomic-embed-vision-v1.5}}
& \cite{nomic2024vision} \\
Pixtral 12B
  & Mistral + Vision Encoder
  & 12B
  & \href{https://huggingface.co/mistralai/Pixtral-12B-2409}{\texttt{mistralai/Pixtral-12B-2409}}
  & \cite{pixtral2024}\\

\bottomrule
\end{tabular}%
}
\end{table*}
\input{resultsTableBolded}

We structurally tie the LoRA ranks ($r_\text{vis} = r$) and scaling ($\alpha_\text{lora} = 2r$). Additionally, we enforce the ordering $\delta_\text{var} < \delta_\text{orig}$ by deriving the variant margin as $\delta_\text{var} = \delta_\text{orig} - \delta_\text{gap}$ with $\delta_\text{gap} > 0$. 
The search space for the hyperparameter tuning is given in \cref{app:hpo}.

\section{Experimental Results}
\label{cha:experiments}

\subsection{Datasets}
\label{sec:datasets}

The publicly available PlantUML sequence-diagram corpus, released by Bates~\etal~\cite{BATES2025100660} and originally constructed for UML-to-code generation, pairs each synthetic diagram with its PlantUML source. This ground-truth alignment between rendered image and underlying graph is what our augmentation protocol relies on to generate perturbed variants. The corpus is published in several difficulty tiers, of which the \emph{extra-large} tier, containing the diagrams with the most participants and the longest interaction sequences, is the largest and the most structurally diverse. From a sample of 8058 images in this tier, we apply the four structural perturbations (\textit{edge\_delete}, \textit{node\_mask}, \textit{random\_edge}, \textit{random\_nodes}) to construct one \textit{family}. Candidates with too few nodes or edges to admit at least one valid perturbation are excluded. After filtering, \textbf{$2{,}110$ families} remain. In addition, we use an internal proprietary dataset from which we generate \textbf{5043 families} of images.

The families are split into training, validation, and test partitions at approximately $80:10:10$ ratio at the \emph{family level}, so that no anchor or any of its derived variants appears in more than one partition. These splits are done independently for the public and proprietary datasets and all training and evaluation for them done separately. \Cref{app:dataset} has more information on the data splits and variant proportions.

Each test family is paired with a natural-language query generated by Amazon Nova Premier\footnote{Model identifier \texttt{us.amazon.nova-premier-v1:0} via Amazon Bedrock.}, prompted on the anchor's PlantUML source to describe all participants, chronological interactions, and fragments, while omitting invisible edges. We use the raw model outputs without post-filtering. Please refer to \cref{app:prompt} for an example of the prompt and output.

We evaluate open-corpus retrieval using test queries where the ground-truth document is the anchor. We test two configurations: \emph{originals-only}  measures conventional text-to-diagram accuracy, while \emph{originals + variants} tests structural sensitivity by forcing the retriever to distinguish topological differences from lexical similarities.

We report Mean Reciprocal Rank (MRR), Recall@$k$ ($k \in \{1,5\}$) for the anchor. To explicitly capture structural disambiguation, we also report Normalised Discounted Cumulative Gain (NDCG@30) using graded relevance: $\mathit{rel} = 3$ for the anchor, $\mathit{rel} = 1$ for any same-family variant, and $\mathit{rel} = 0$ otherwise.

We use multiple embedding models for this study. Table \ref{tab:models} summarizes the models, their source and Hugging face identifiers. 

\subsection{Results}
\label{sec:comparison}

Our experimental results are shown in Table \ref{tab:main_results}. We evaluate five embedding models on both public and proprietary datasets. ColQwen2.5 v0.2 incorporates a prior LoRA fine-tuning~\cite{faysse2025colpaliefficientdocumentretrieval} and is evaluated zero-shot; all other models are fine-tuned using our dual-LoRA approach. For each dataset, we report retrieval performance on the original images alone, and on an enhanced corpus containing structural distractors.

\begin{figure}[!t]
  \centering
  \includegraphics[width=\linewidth]{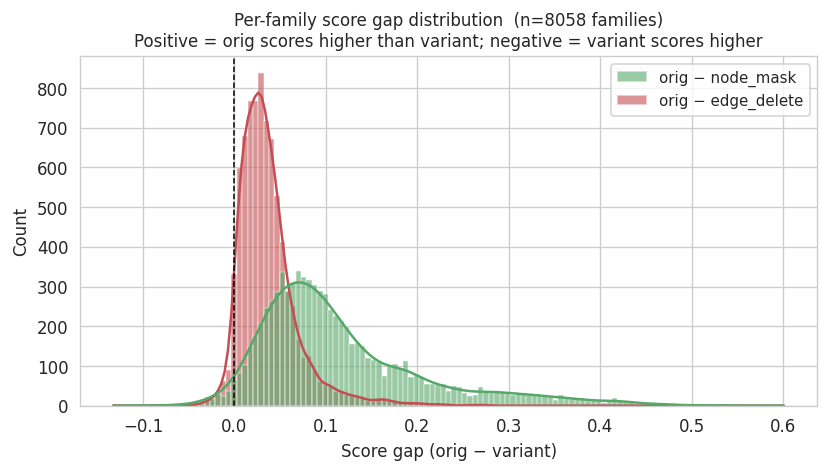}
\caption{Distributions of the similarity score difference between a query and the corresponding image, when the original diagrams are modified, evaluated using the fine-tuned ColQwen2.5 model. The green distribution represents the score difference when a single node label is masked; it shifts further right compared to the un-tuned baseline, indicating increased sensitivity to node-label changes. The red distribution represents the score difference when an edge is deleted; it also shifts away from zero, revealing the fine-tuned model has gained awareness of edge perturbations. Together, these distributions demonstrate that fine-tuning improves sensitivity to both node-label and topological structure changes.}
\label{fig:gap_histogram_finetuned}
\end{figure}
 
The first observation which is important is the strong reduction in performance across models in the presence of distractors. Even state-of-the-art (SOTA) models like `ColQwen2.5 v0.2' go from near perfect retrieval to very poor performance. This is further validation that off-the-shelf embedding models are `OCR-dominant' and fail when forced to disambiguate identical text with different topologies. The presence of distractors reflects real-world conditions, where sequence diagrams often share components but encode different workflows. The poorer performance on the proprietary dataset show this to a limited extent. 

Second, we note that despite base models having varying levels of performance (e.g. Colpali has perfect MRR performance  on public dataset but Nomic has only $6.8$ MRR) the finetuned model improves with distractors present. ColQwen2.5-base jumps from a baseline MRR of $9.2$ to $75.2$ on the Public Distractor dataset, and from $12.8$ to $81.1$ on the Proprietary split. This demonstrates the generalizability of our training objective across different embedding architectures, including single-vector models like CLIP-ViT, Pixtral and Nomic. 

Third,  the performance improvement scales robustly for dataset sizes. For example, the Proprietary Distractor search space has $N=50370$ images, yet the finetuned ColQwen2.5-base still achieves an $81.1$ MRR. This proves the retriever successfully isolates the correct anchor even as the corpus size increases.

% Fourth, late-interaction models (ColQwen2.5, ColPali) vastly outperform single-vector models (CLIP-ViT, Nomic) across every metric and maintain better performance even with distractors. Single-vector models struggle to capture fine-grained topological correspondence; even after fine-tuning, Nomic peaks at a dismal $12.2$ MRR on the Proprietary Distractor split. The improvement on CLIP-ViT is also limited to 24.8 MRR. This supports the argument that keeping token-level embeddings is an architectural prerequisite for this specific visual reasoning task. However, one must be cognizant of the fact that Nomic and CLIP-ViT models we have trained are smaller (see Table \ref{tab:models}) so not all the difference in performance should be attributed to the architecture alone.

Fourth, late-interaction models (ColQwen2.5, ColPali) vastly outperform single-vector models (CLIP-ViT, Nomic) across every metric and maintain better performance even with distractors. Single-vector models struggle to capture fine-grained topological correspondence; even after fine-tuning, Nomic peaks at a dismal $12.2$ MRR on the Proprietary Distractor split. The improvement on CLIP-ViT is also limited to 24.8 MRR. This supports the argument that keeping token-level embeddings is an architectural prerequisite for this specific visual reasoning task. However, one must be cognizant of the fact that the Nomic and CLIP-ViT models we have trained are considerably smaller (see Table~\ref{tab:models}), so not all the difference in performance should be attributed to architecture alone. Pixtral is a notable exception here --- at 12B parameters, its sheer capacity appears to partially compensate for the absence of late interaction, suggesting that the architectural gap between single-vector and multi-vector models may narrow as model scale increases. Nevertheless, late-interaction models remain the more parameter-efficient path to structural sensitivity, achieving superior performance without requiring an order-of-magnitude increase in model size.

Beyond MRR, analyzing Recall and NDCG metrics reveals deeper behavioral shifts in how the models process structural distractors. The Recall@5 (R@5) metric demonstrates that fine-tuned late-interaction models achieve near-perfect neighborhood retrieval. On the Distractor splits, the fine-tuned ColQwen2.5-base and ColPali maintain R@5 scores between $94.4$ and $98.2$ across both datasets. Even when the model does not place the exact anchor at rank one, it reliably isolates the correct graph family and narrows the candidates down to the top five.

However, the gap between R@1 and R@5 highlights the extreme difficulty of perfect topological disambiguation. For instance, the fine-tuned ColQwen2.5-base on the Public Distractor split achieves an R@5 of $98.2$ but an R@1 of $61.5$. This indicates that while the model has learned structural sensitivity, the structural variants remain strong attractors, and the model occasionally swaps the anchor with a highly plausible variant at the very top position.

The NDCG@30 metric, which awards partial credit for retrieving same-family variants, exposes the exact nature of the baseline models' failure. Baseline models achieve surprisingly high NDCG@30 scores on the Distractor splits despite abysmal R@1 scores. For example, the ColPali baseline scores $82.8$ NDCG@30 but only $9.0$ R@1 on the Public Distractor split. This proves baselines are successfully using lexical overlap to find the correct \emph{family} of diagrams, but fail to rank the anchor above the variants because they cannot resolve edge topology. Fine-tuning pushes this NDCG score into the 90s, indicating that the model learns to correctly reorder the family internally.

Finally, acquiring structural sensitivity does not degrade baseline text-reading capabilities. While Colpali sees a reduction on the Public Original task (MRR dropping from $100.0$ to $97.1$), it gains over $50$ MRR points (from $30.8$ to $82.2$) on the Distractor split. For ColQwen2.5-base, the finetuning actually acts as a general capability boost, improving performance across both the easy and hard tasks (jumping from $56.0$ to $93.1$ MRR on Proprietary Original).

Figure~\ref{fig:gap_histogram_finetuned} displays the similarity gap distributions under node-mask and edge-delete perturbations for the fine-tuned model. Comparing this with the baseline (Figure~\ref{fig:gap_histogram}), two distinct shifts are visible. First, the baseline model exhibited a sharp disparity: changing a node label caused a large drop in similarity, whereas deleting an edge had almost no impact (centered at zero). Second, in the fine-tuned model, edge-deletion causes a pronounced change in similarity, shifting the red distribution significantly to the right. This creates a substantial overlap between the two distributions. Notably, the \textit{node\_mask} variant was excluded from training; its continued strong gap indicates a fundamental, generalized structural uplift in the embedding space rather than mere memorization of the training objective. 

Our purpose with the training was to introduce \emph{structural sensitivity} to the model. The distributional analysis, alongside the retrieval performance across datasets, establishes that our methodology successfully achieves this goal.

\subsection{Robustness and Ablation Study}
\label{sec:robustness}

\begin{figure*}[!t]
  \centering
  \includegraphics[width=\linewidth]{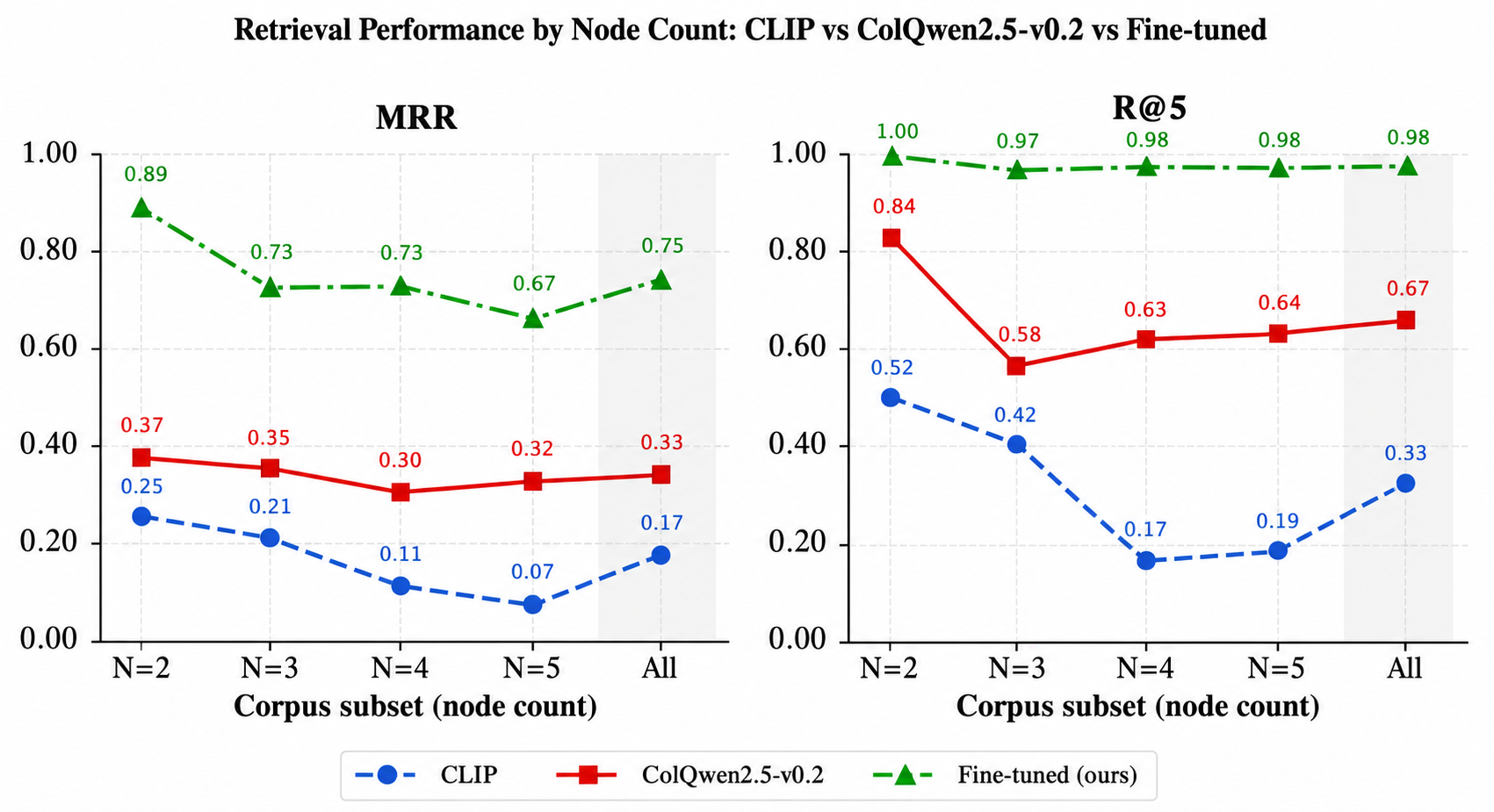}
  \caption[Retrieval performance by node count: CLIP vs.\ ColQwen2.5 v0.2 vs.\ \protect\methodname{}.]{Retrieval performance on the test split partitioned by anchor node count $N \in \{2,3,4,5\}$ and
    on the full set (rightmost, shaded). CLIP (blue, dashed), the
    single-vector retriever, degrades sharply as the number of nodes
    grows, while the two multi-vector late-interaction models,
    ColQwen2.5 v0.2 (red) and \methodname{} (green), remain
    comparatively flat across complexity.}
  \label{fig:by_node_count}
\end{figure*}

%% CONDENSATION COMMENT 11: Robustness section - condensed explanation of why single-vector fails.
%% Removed redundant statement "The reason is structural" followed by the same explanation twice (once implicitly, once explicitly).

\Cref{fig:by_node_count} partitions the test split by anchor node count $N \in \{2, 3, 4, 5\}$ and re-evaluates each model under the originals + variants configuration on the public dataset. The single-vector retriever CLIP degrades sharply as diagrams grow: R@5 falls from $0.52$ to $0.19$ and MRR from $0.25$ to $0.07$. The two multi-vector late-interaction models hold up far better, indicating the collapse is specific to the single-vector regime. CLIP compresses entire diagrams into one embedding, which must summarize proportionally more content as nodes and edges increase, eroding discriminative power; late interaction keeps one embedding per patch and does not face this bottleneck. Building retrieval for semantically-heavy tasks based on a multi-vector backbone is thus preferred to single-vector embeddings.

% \subsection{Ablation Study}
% \label{sec:ablation}

We isolate the contribution of each loss term in \cref{eq:total} by retraining \methodname{} under four cumulative configurations of $\{\mathcal{L}_\text{CMA}, \mathcal{L}_\text{var}, \mathcal{L}_\text{floor}\}$. All runs share the dual-LoRA architecture, optimiser, schedule, and hard-negative sampler of the main run, so any difference between rows is attributable to the loss formulation alone. Evaluation is on the originals + variants pool of the public dataset, with results in \cref{tab:ablation_loss}.

\begin{table}[t]
  \caption[Loss-component ablation on the originals + variants pool.]{Loss-component ablation on the originals + variants pool.
    All runs start from ColQwen2.5-base with identical dual-LoRA
    architecture, optimiser, schedule, and hard-negative sampler; only
    the active loss terms differ. The full objective is highlighted; the
    first row is the ColQwen2.5-base starting point from Table
    \ref{tab:main_results}, included for reference.}
  \label{tab:ablation_loss}
  \centering
  \setlength{\tabcolsep}{4pt}
  \begin{tabular}{lcccc}
    \toprule
    \textbf{Configuration}                            & \textbf{MRR}     & \textbf{R@1}     & \textbf{R@5}     & \textbf{NDCG@30} \\
    \midrule
    ColQwen2.5-base (start)                             & $9.2$            & $2.7$            & $16.7$           & $27.2$           \\
    \midrule
    $\mathcal{L}_\text{CMA}$ only                       & $38.0$           & $14.0$           & $84.2$           & $83.3$           \\
    $\mathcal{L}_\text{CMA} + \mathcal{L}_\text{var}$   & $55.8$           & $36.7$           & $87.8$           & $77.8$           \\
    $\mathcal{L}_\text{CMA} + \mathcal{L}_\text{floor}$ & $30.7$           & $6.8$            & $73.3$           & $82.9$           \\
    \rowcolor{gray!10}
    Full (\methodname{})                                & $\mathbf{75.2}$  & $\mathbf{61.5}$  & $\mathbf{98.2}$  & $\mathbf{92.5}$  \\
    \bottomrule
  \end{tabular}
\end{table}

The loss-component ablation of \cref{tab:ablation_loss} isolates the contribution of each term on the originals + variants pool, and the four configurations divide cleanly into two one-sided regimes and their synthesis. Every fine-tuned run improves enormously on the ColQwen2.5-base starting point, but they differ in whether they optimize for family neighborhood clustering or strict top-rank anchor precision.

Cross-modal alignment alone clusters each family near the top of the ranking (R@5 $84.2$) yet seldom places the anchor first, leaving R@1 at a low $14.0$ and MRR at $38.0$. The contrastive objective pulls the whole family upward without separating the anchor from its structural twins. The two structural terms then move this baseline in opposite directions. Adding $\mathcal{L}_\text{floor}$ stabilizes the family neighborhood, but with no within-family ordering signal it causes top-rank retrieval to collapse, with R@1 slipping to $6.8$ and MRR dropping to $30.7$ (below even cross-modal alignment alone). The floor packs the family tightly together near the top without deciding which member is the anchor. This mirrors the `ColQwen2.5 v0.2'  profile from \cref{tab:main_results}, where a solid neighbourhood retrieval sits beside a collapsed top-rank accuracy. Adding $\mathcal{L}_\text{var}$ instead has the mirror-image effect: R@1 more than doubles to $36.7$ and MRR jumps to $55.8$ as the anchor is pushed above its perturbations, but without the floor bounding the space, the broader neighborhood cohesion weakens, and NDCG@30 degrades to its lowest fine-tuned mark ($77.8$). Intra-family ordering without a floor sharpens the rankings it can place while letting other target families slide down the corpus.

The full objective is where the two terms compose rather than compete. With both active, R@1 reaches $61.5$ and MRR reaches $75.2$, well beyond either single-term addition, while R@5 achieves a near-perfect $98.2$ and NDCG@30 hits its maximum at $92.5$. The reading is straightforward. $\mathcal{L}_\text{floor}$ bounds each family inside a highly ranked region, and $\mathcal{L}_\text{var}$, operating within that bounded region, supplies the gradient that ranks the anchor above its twins. Neither term substitutes for the other: floor without variance secures the neighborhood cluster but not the exact anchor, while variance without floor sharpens individual anchor placement but loses the safety net of the neighborhood boundaries. Combining the two factors triggers a structural synthesis, enabling a nearly ninefold increase in R@1 accuracy ($6.8 \rightarrow 61.5$) over the floor-only approach. On the distractor-free originals-only pool, every configuration is near-saturated (MRR $\ge 93.0$), confirming that the structural regime introduced by the variants is where these differences live.

\section{Conclusions}
\label{cha:conclusion}

We characterized the OCR-dominant failure mode of multi-vector vision--language retrievers on UML sequence diagrams and proposed \methodname{}, a dual-LoRA fine-tuning approach that recovers structural sensitivity while preserving general retrieval competence. The intervention combines three elements: an augmentation protocol generating structural variants under graph-edit-distance control; a three-term objective adding an intra-family contrastive loss and a floor-hinge to standard cross-modal alignment; and a dual-LoRA adapter arrangement targeting the specific model sites where the failure originates.

%% CONDENSATION COMMENT 3: Empirical findings paragraph - simplified from threefold structure
%% Original listed findings 1-3 with extensive repetition of metrics. Condensed to focus on key results.
%% Findings now emphasize the three main contributions without metric redundancy.

Our empirical findings are threefold. First, \methodname{} significantly outperforms baseline models across all datasets when structural distractors are present, while preserving near-perfect accuracy on standard distractor-free retrieval tasks. 
% Second, complexity breakdowns reveal that single-vector retrievers like CLIP degrade sharply on larger diagrams, whereas multi-vector architectures remain robust.
Second, complexity breakdowns reveal that single-vector retrievers (CLIP-ViT, Nomic) degrade sharply on larger diagrams, whereas multi-vector architectures remain robust. Pixtral, as with the overall results, is a partial exception owing to its scale.
Third, ablation confirms our loss terms compose effectively: the floor-hinge secures the neighbourhood tail, while the intra-family loss drives exact anchor placement. 

%% CONDENSATION COMMENT 4: Limitations section - moved to Future Work subsection below.
%% This reduces repetition since Future Work already covers extensibility and next steps.
%% Moving limitations discussion there allows more space for novel contributions.

%% CONDENSATION COMMENT 5: Future Work section - condensed to focus on key extensions
%% Original had three full subsections with extensive detail on testing each axis.
%% Condensed to single paragraph format highlighting the main three axes without redundancy.

Future work spans three axes. First, we aim to verify if this family-contrastive recipe transfers to other multi-vector backbones and whether optimal adapter placement shifts with pretraining. Second, extending the evaluation to other UML formalisms (class, state, activity diagrams) and diverse human-authored collections will test the approach's broader applicability. The substantial gains on the proprietary corpus suggest high value in these noisier, real-world datasets. Third, we plan to explore extended training schedules, broader hyperparameter searches, and higher-order topological edits (e.g., motif insertion, participant role swaps, temporal reordering) to further test the limits of structural sensitivity.

\bibliographystyle{splncs04}
\bibliography{main}

\appendix

\section{Hyperparameter Space}
\label[appendix]{app:hpo}

\Cref{tab:hpo} lists the Optuna search space used for the dual LoRA adaptation.

\begin{table}[!ht]
  \caption{Optuna search space for hyperparameters for the dual LoRA adaptation. The upper block lists the searched hyperparameters with their sampling distribution and range; the lower block lists quantities fixed by construction.}
  \label{tab:hpo}
  \centering
  \small
  \renewcommand{\arraystretch}{1.2}
  \setlength{\tabcolsep}{4pt}
  \begin{tabular}{lll}
    \toprule
    \textbf{Hyperparameter} & \textbf{Symbol} & \textbf{Search space} \\
    \midrule
    Learning rate          & $\eta$               & $[5\!\times\!10^{-5},\, 5\!\times\!10^{-4}]$, log \\
    CMA temperature        & $\tau_\text{cma}$    & $[0.02,\, 0.10]$, log \\
    Variant temperature    & $\tau_\text{var}$    & $[0.02,\, 0.10]$, log \\
    Anchor floor margin    & $\delta_\text{orig}$ & $[0.05,\, 0.40]$ \\
    Margin gap             & $\delta_\text{gap}$  & $[0.02,\, 0.15]$ \\
    Variant-loss weight    & $\beta$              & $[0.1,\, 2.0]$, log \\
    Floor-loss weight      & $\gamma$             & $[0.1,\, 2.0]$, log \\
    LoRA rank              & $r$                  & $\{16,\, 32,\, 64\}$ \\
    Warm-up fraction       & $\alpha$             & $[0.10,\, 0.30]$ \\
    Hard-negative ratio    & $\pi_\text{hn}$      & $[0.3,\, 0.7]$ \\
    \midrule
    \multicolumn{3}{l}{\emph{Derived (not searched):}} \\
    Variant floor margin   & $\delta_\text{var}$  & $\delta_\text{orig} - \delta_\text{gap}$ \\
    Vision LoRA rank       & $r_\text{vis}$       & $=\,r$ \\
    LoRA scaling           & $\alpha_\text{lora}$ & $=\,2r$ \\
    Vision learning rate   & $\eta_\text{vis}$    & $=\,\eta/2$ \\
    \bottomrule
  \end{tabular}
\end{table}

\section{Dataset Description}
\label[appendix]{app:dataset}

The dataset comprises two corpora: a public corpus and an internal (proprietary) corpus.
\Cref{tab:dataset_stats} summarises the key statistics of both corpora, including
the number of families across splits, the average number of structural variants
per family, and the complexity of anchor graphs in terms of node count.

\begin{table*}[!t]
\centering
\caption{Dataset statistics for the public and proprietary corpora.}
\label{tab:dataset_stats}
\renewcommand{\arraystretch}{1.3}
\resizebox{\textwidth}{!}{%
\begin{tabular}{lcccc|ccc|ccc}
\toprule
 & \multicolumn{4}{c|}{\textit{Corpus overview (No. families)}} & \multicolumn{3}{c|}{\textit{Per-family variant averages}} & \multicolumn{3}{c}{\textit{Anchor complexity (nodes)}} \\
\cmidrule(lr){2-5} \cmidrule(lr){6-8} \cmidrule(lr){9-11}
  & Training & Validation & Test & \textbf{Total} & edge\_delete & random\_edge & random\_nodes & Mean & Max & $\leq$8 nodes \\
\midrule
\textbf{Public}    & 1,683 & 206 & 221 & \textbf{2110} & 2.35 & 2.90 & 2.44 & 3.35 & 5  & 100\%  \\
\textbf{Proprietary}  & 4,024 & 499 & 520 & \textbf{5043}& 2.98 & 2.99 & 3.00 & 4.74 & 34 & 97.8\% \\
\bottomrule
\end{tabular}%
}
\end{table*}

\section{Sample Family and Variants}
\label[appendix]{app:family}

\begin{figure*}[!t]
  \centering
  \begin{subfigure}[t]{0.48\textwidth}
    \centering
    \includegraphics[width=\linewidth]{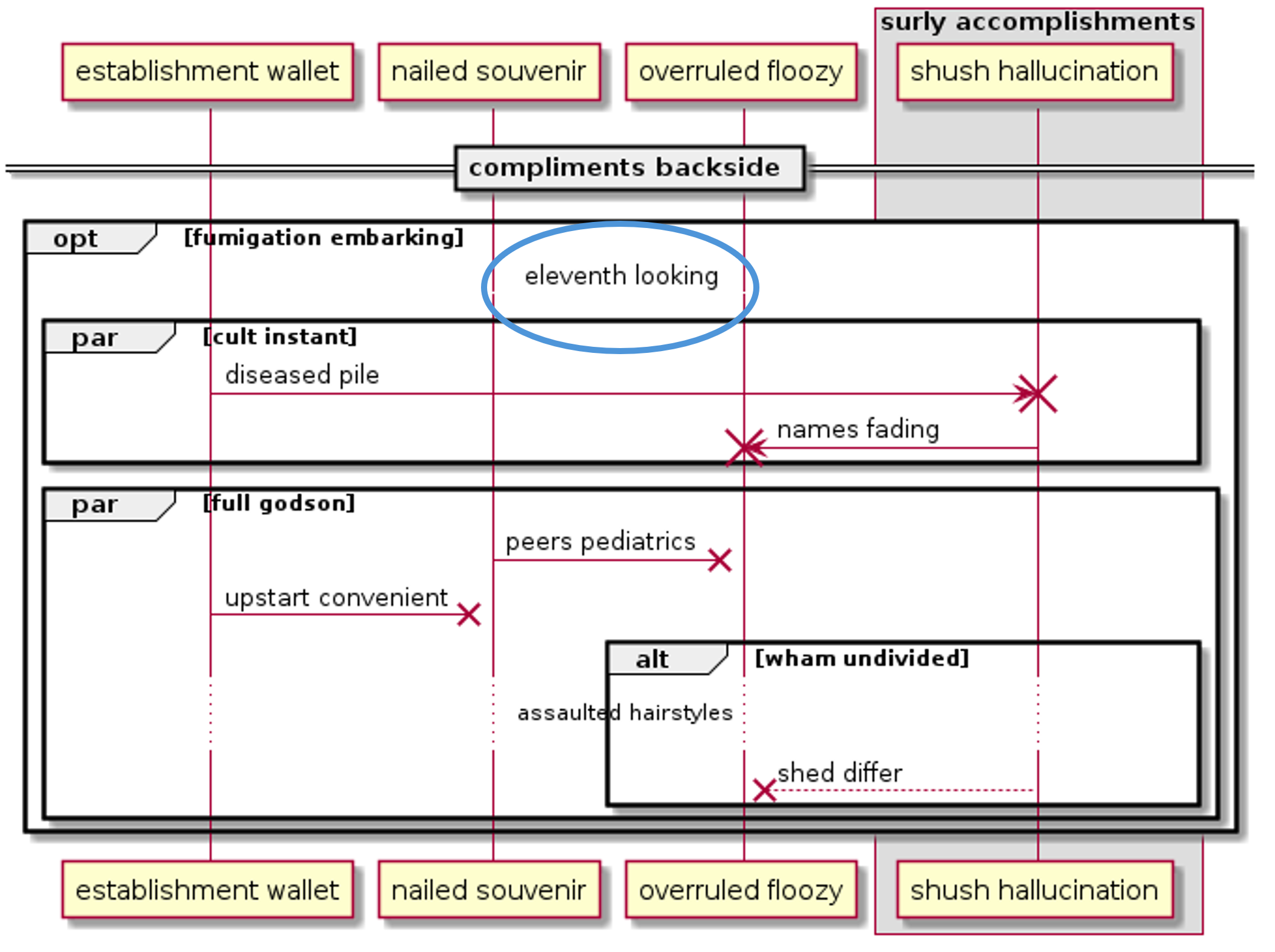}
    \caption{\textit{edge\_delete}: the edge \textbf{eleventh looking} is deleted between two participants.}
    \label{fig:family_ed}
  \end{subfigure}\hfill
  \begin{subfigure}[t]{0.48\textwidth}
    \centering
    \includegraphics[width=\linewidth]{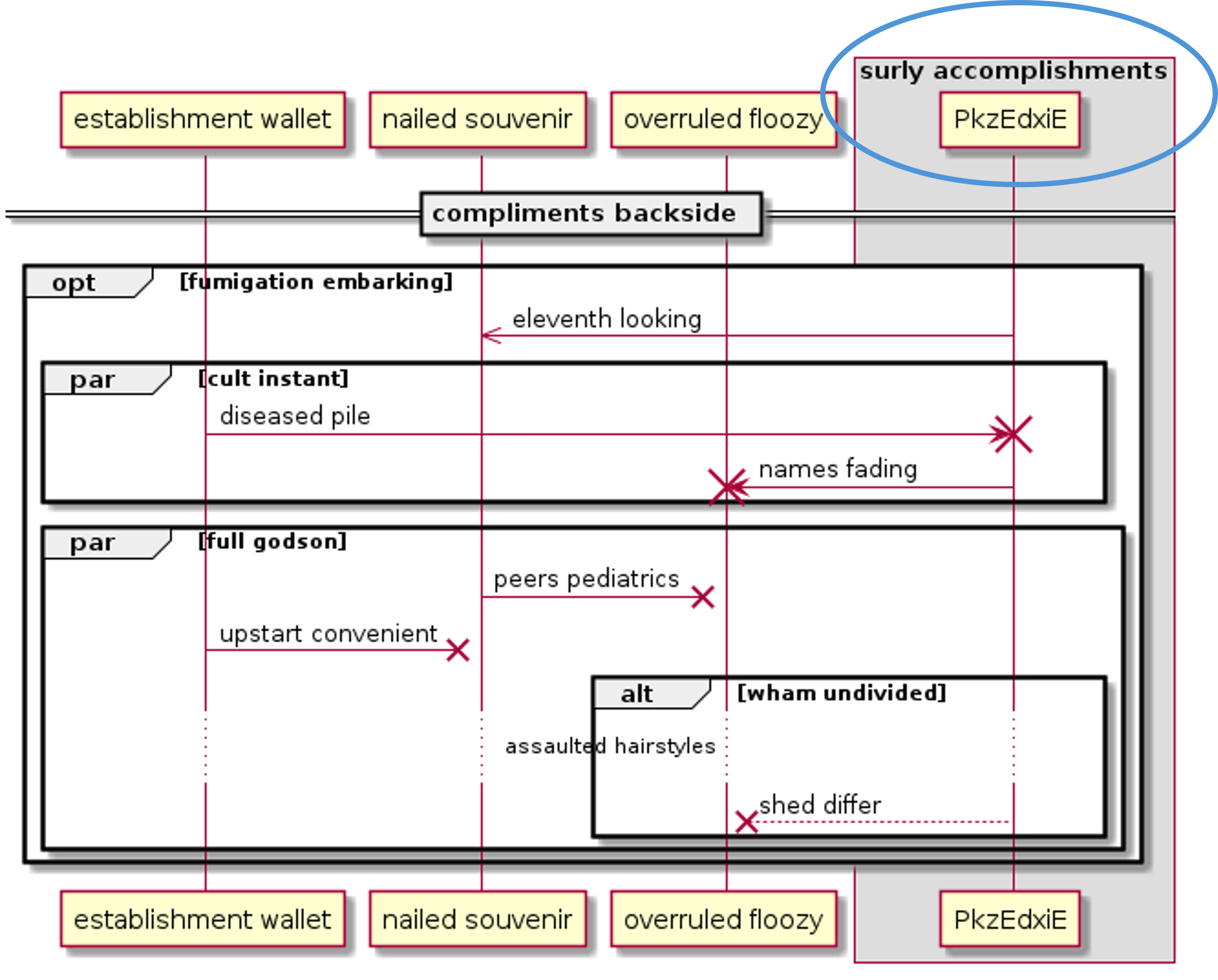}
    \caption{\textit{node\_mask}: the node \textbf{shush hallucination} is masked with a random string.}
    \label{fig:family_nm}
  \end{subfigure}

  \medskip
  \begin{subfigure}[t]{0.48\textwidth}
    \centering
    \includegraphics[width=\linewidth]{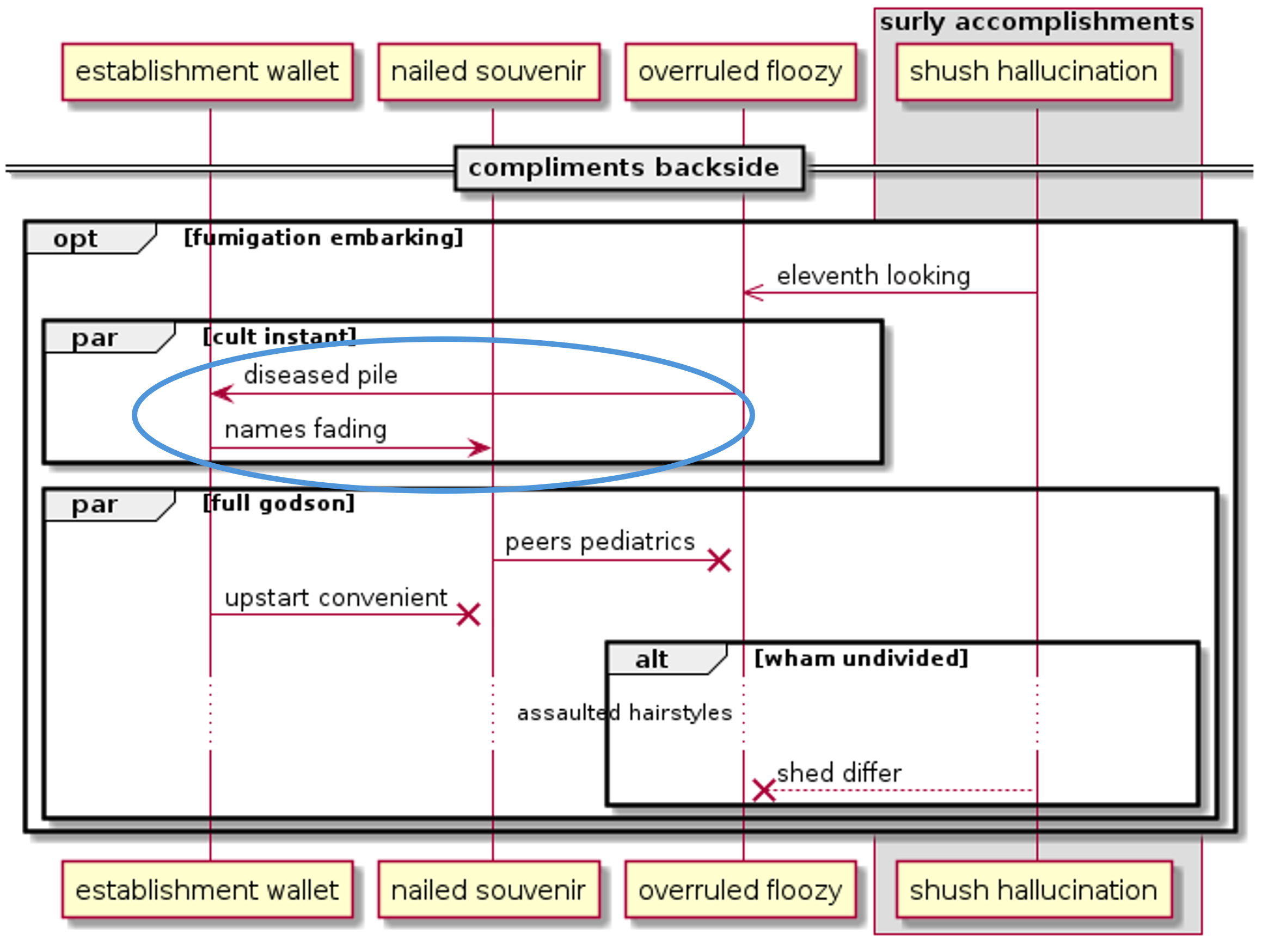}
    \caption{\textit{random\_edge}: the edges \textbf{diseased pile} and \textbf{names fading} have their source and target participants randomly rewired.}
    \label{fig:family_re}
  \end{subfigure}\hfill
  \begin{subfigure}[t]{0.48\textwidth}
    \centering
    \includegraphics[width=\linewidth]{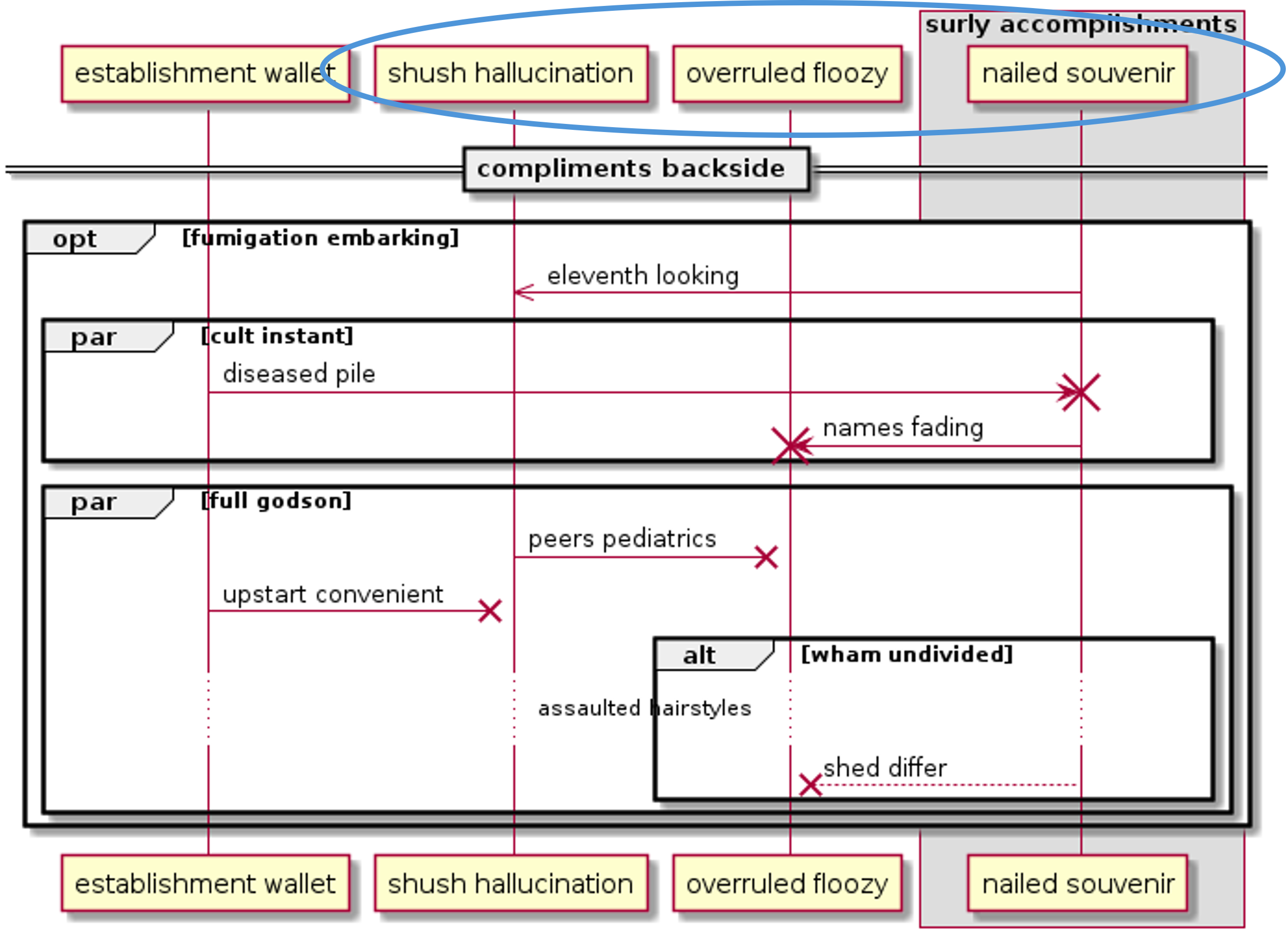}
    \caption{\textit{random\_nodes}: the nodes \textbf{shush hallucination} and \textbf{nailed souvenir} are randomly swapped in position.}
    \label{fig:family_rn}
  \end{subfigure}
  \caption{Structural variants derived from the anchor diagram in \cref{fig:family_example}.}
  \label{fig:family_variants}
\end{figure*}

The anchor diagram of \cref{fig:family_example} is generated from the following PlantUML source. \Cref{fig:family_variants} shows the four structural variants derived from it.

\begin{lstlisting}[language={}, basicstyle=\footnotesize\ttfamily, backgroundcolor=\color{gray!8}, frame=single, rulecolor=\color{gray!40}]
@startuml
participant "establishment wallet" as 0
participant "nailed souvenir" as 1
participant "overruled floozy" as 2
box "surly accomplishments"
participant "shush hallucination" as 3
end box
opt fumigation embarking
3 ->> 1: eleventh looking
par cult instant
0 -> 3!! : diseased pile
3 -> 2!! : names fading
end
par full godson
1 ->x 2: peers pediatrics
0 ->x 1: upstart convenient
alt wham undivided
...assaulted hairstyles...
3 -->x 2: shed differ
@enduml
\end{lstlisting}

\section{Prompt Template and Generated Query Examples}
\label[appendix]{app:prompt}

\begin{figure*}[!t]
    \centering
    \includegraphics[width=0.55\textwidth]{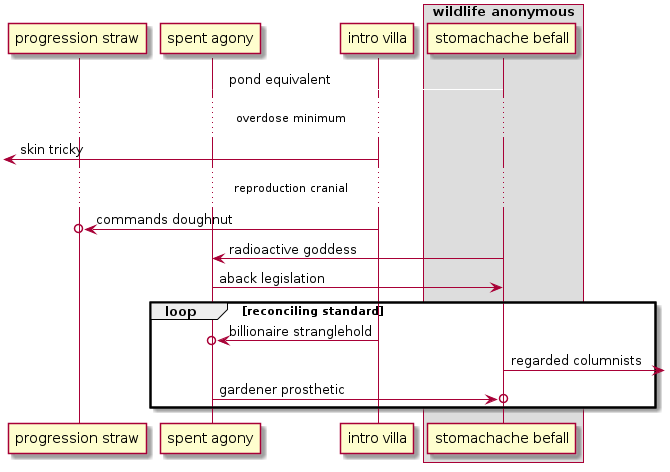}

    \medskip
    \begin{minipage}{0.9\textwidth}
    \small\itshape
    ``This UML sequence diagram features four participants labeled
    progression straw, spent agony, intro villa,
    and stomachache befall (contained within a box labeled
    wildlife anonymous). The first interaction shows intro
    villa sending an asynchronous commands doughnut message to
    progression straw, followed by stomachache befall
    sending radioactive goddess to spent agony.
    Spent agony then returns aback legislation to
    stomachache befall. A loop labeled reconciling
    standard begins, where intro villa asynchronously sends
    billionaire stranglehold to spent agony.
    Simultaneously, stomachache befall sends a self-message
    regarded columnists, and spent agony replies with
    gardener prosthetic to stomachache befall.
    Activation bars appear during message exchanges, indicating participant
    activity periods. The diagram uses solid arrows for synchronous calls
    and dashed arrows for asynchronous messages and returns.''
    \end{minipage}
    \caption{Example PlantUML sequence diagram and its generated textual description produced by the prompt template.}
    \label{fig:prompt-example}
\end{figure*}

The following prompt template was used to generate textual descriptions from PlantUML sequence diagram source code. \Cref{fig:prompt-example} shows an example diagram and the description generated for it.

\begin{lstlisting}[language={}, basicstyle=\scriptsize\ttfamily, breaklines=true, columns=fullflexible, backgroundcolor=\color{gray!8}, frame=single, rulecolor=\color{gray!40}]
You are writing a detailed image caption for a UML sequence diagram
rendered from PlantUML source code. The caption will be used to train
a text-to-image model, so it must precisely describe every visual
element in the rendered diagram.

PLANTUML SOURCE:
{puml_source code}

INSTRUCTIONS:
1. Describe the diagram type (UML sequence diagram).
2. List all participants from left to right using their DISPLAY NAMES
   (the quoted text), not their aliases. Mention their visual stereotype
   if present (e.g., actor, participant, database).
3. Describe every visible interaction in chronological order. For each
   message, state:
   - The sender's display name
   - The receiver's display name
   - The message label
   - Whether it is a synchronous call (solid arrow), a return
     (dashed arrow), or a self-call
4. Mention activation bars when present, describing which participant
   is active during which interactions.
5. Mention any visual groupings such as alt/opt/loop/break fragments
   if present.

CRITICAL RULES:
- SKIP any arrow that uses a white color marker. These edges are
  visually invisible and must NOT appear in the description.
- Use display names only, never aliases or internal identifiers.
- Do NOT mention PlantUML syntax or source code.
- Write as a single cohesive paragraph.
- Be thorough: every visible arrow and participant must be mentioned.
\end{lstlisting}

\end{document}

%% file: texFiles/topHistogram.tex
\begin{figure*}[t!]
  \centering
  \includegraphics[width=0.7\linewidth]{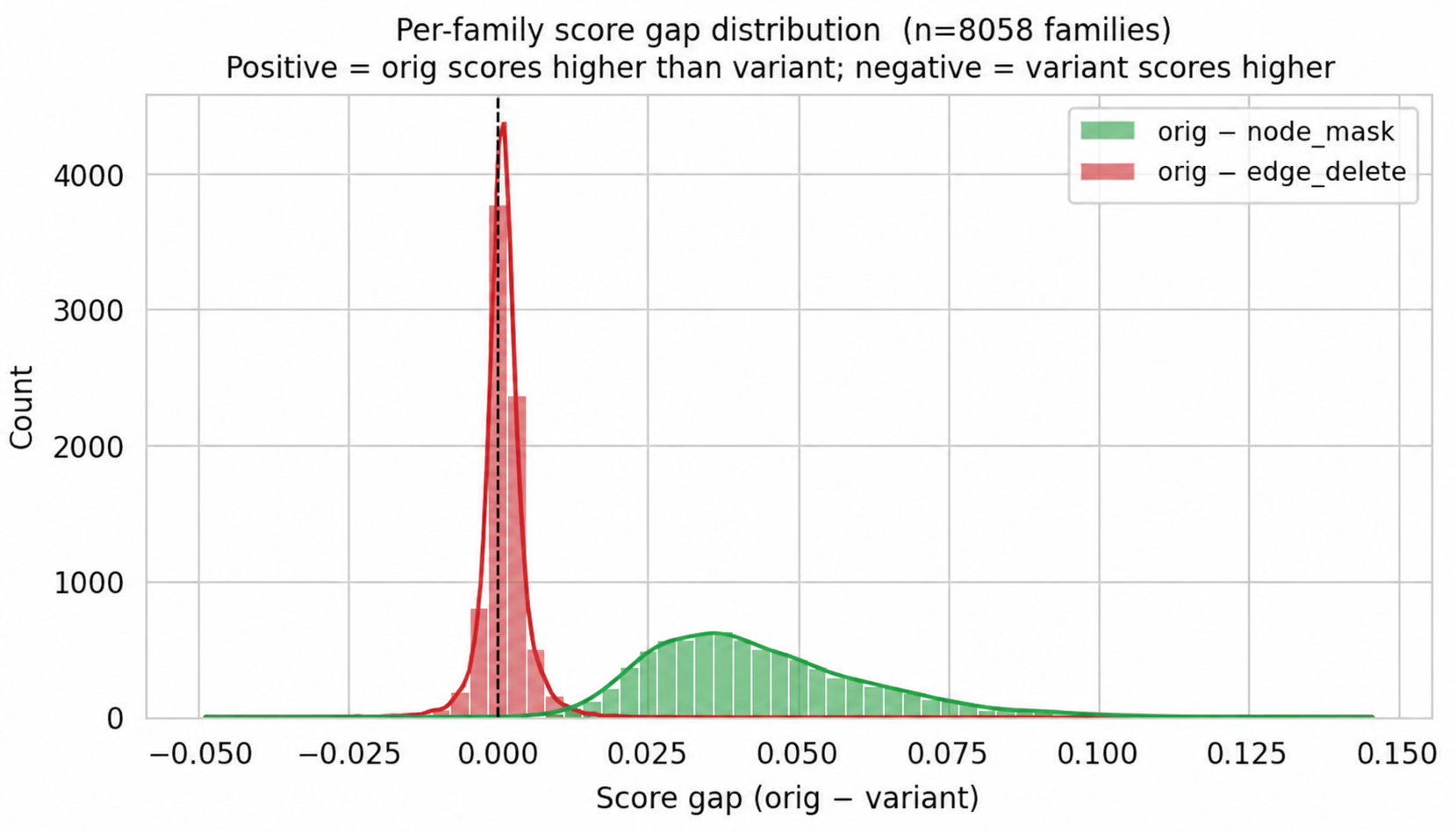}
  \caption{Distributions of the similarity score alteration between a query and the corresponding image, when the original diagrams are modified, evaluated using the un-tuned ColQwen2.5 baseline. The green distribution represents the score difference when a single node label is masked; its shift to the right indicates the model is sensitive to node-label changes. In contrast, the red distribution represents the score alteration when an edge is deleted; because it remains tightly concentrated around zero, it reveals the model is insensitive to edge perturbations. Together, these distributions demonstrate that off-the-shelf vision-language embeddings are heavily reliant on text recognition but nearly blind to topological structure.}
\label{fig:gap_histogram}
\end{figure*}

%% file: resultsTableBolded.tex
% ===== TABLE 2: Retrieval Performance =====
\begin{table*}
\centering
\caption[Retrieval Performance(\%) Comparison]{Retrieval Performance for different models and dataset variants. The best performance on each metric and data split is in bold}
\renewcommand{\arraystretch}{1.2}

\resizebox{\textwidth}{!}{
\begin{tabular}{lll cc cc cc cc}
\toprule
& & & \multicolumn{2}{c}{MRR} & \multicolumn{2}{c}{R@1} & \multicolumn{2}{c}{R@5} & \multicolumn{2}{c}{NDCG@30} \\
\cmidrule(lr){4-5} \cmidrule(lr){6-7} \cmidrule(lr){8-9} \cmidrule(lr){10-11}
Dataset & Type & Model & Baseline & Finetuned & Baseline & Finetuned & Baseline & Finetuned & Baseline & Finetuned \\
\midrule
\multirow{12}{*}{\shortstack{Public\\($N_q$=221)}}
& \multirow{6}{*}{\shortstack{Original\\(N=2110)}}
& ColQwen2.5-base & 29.0 & 99.3 & 24.4 & 99.1 & 33.0 & 99.5 & 32.1 & 99.4 \\
& & Colpali & \textbf{100.0} & 97.1 & \textbf{100.0} & 95.0 & \textbf{100.0} & \textbf{100.0} & \textbf{100.0} & 97.8 \\
& & ColQwen2.5 v0.2 & \textbf{100.0} & - & \textbf{100.0} & - & \textbf{100.0} & - & \textbf{100.0} & - \\
& & ClipViT & 47.4 & 97.0 & 40.7 & 96.3 & 54.7 & 98.1 & 51.9 & 97.3 \\
& & Nomic   & 6.8 & 43.4 & 5.4 & 32.1 & 8.1 & 57.0 & 8.2 & 52.5 \\
& & Pixtral & 17.7 & \textbf{100.0} & 10.4 & \textbf{100.0} & 25.3 & \textbf{100.0} & 22.9 & \textbf{100.0} \\
\cmidrule(l){2-11}
& \multirow{6}{*}{\begin{tabular}[c]{@{}l@{}}Original+\\Distractors\\(N=18330)\end{tabular}}
& ColQwen2.5-base & 9.2 & 75.2 & 2.7 & 61.5 & 16.7 & 98.2 & 27.2 & 92.5 \\
& & Colpali & 30.8 & 82.2 & 9.0 & 71.9 & 66.0 & 95.9 & 82.8 & 91.7 \\
& & ColQwen2.5 v0.2 & 33.4 & - & 9.0 & - & 66.5 & - & 83.6 & - \\
& & ClipViT & 16.5 & 42.3 & 5.4 & 19.0 & 33.0 & 80.0 & 42.6 & 83.7 \\
& & Nomic   & 2.5 & 11.8 & 0.9 & 2.2 & 4.9 & 21.2 & 6.3 & 35.2 \\
& & Pixtral & 5.7 &\textbf{ 88.3} & 1.8 & \textbf{81.4} & 9.9 & \textbf{100.0} & 16.0 & \textbf{97.1} \\
\midrule
\multirow{12}{*}{\shortstack{Proprietary\\($N_q$=520)}}
& \multirow{6}{*}{\shortstack{Original\\(N=5043)}}
& ColQwen2.5-base & 56.0 & 93.1 & 46.9 & 88.5 & 65.6 & 97.9 & 60.7 & 94.3 \\
& & Colpali & 96.0 & 97.9 & 95.0 & 96.5 & 97.6 & \textbf{99.6} & 96.3 & 98.1 \\
& & ColQwen2.5 v0.2 & \textbf{98.7} & - & \textbf{98.3} & - & 99.2 & - & \textbf{98.7} & - \\
& & ClipViT & 26.5 & 79.8 & 19.2 & 73.6 & 33.6 & 87.6 & 31.4 & 73.5 \\
& & Nomic   & 11.4 & 22.6 & 7.6 & 13.8 & 13.4 & 30.3 & 14.1 & 29.3 \\
& & Pixtral & 36.3 & 96.5 & 28.6 & 94.8 & 44.2 & 98.6 & 41.7 & 97.3 \\
\cmidrule(l){2-11}
& \multirow{6}{*}{\begin{tabular}[c]{@{}l@{}}Original+\\Distractors\\(N=50370)\end{tabular}}
& ColQwen2.5-base  & 12.8 & 81.1 & 1.7 & 69.2 & 23.7 & 96.2 & 44.7 & 85.6 \\
& & Colpali & 26.0 & 77.2 & 5.1 & 64.6 & 56.3 & 94.4 & 79.3 & 86.3 \\
& & ColQwen2.5 v0.2 & 29.8 & - & 7.1 & - & 61.7 & - & 82.3 & - \\
& & ClipViT & 5.4 & 26.1 & 1.1 & 9.2 & 8.6 & 50.0 & 19.2 & 62.1 \\
& & Nomic   & 2.2 & 12.2 & 0.1 & 7.1 & 4.2 & 15.7 & 8.1 & 17.7 \\
& & Pixtral & 7.9 &\textbf{ 89.0 }& 0.9 & \textbf{82.8} & 15.9 & \textbf{96.7} & 29.6 & \textbf{92.1} \\
\bottomrule
\end{tabular}
\label{tab:main_results}
}
\end{table*}

%% file: main.bbl
\begin{thebibliography}{10}
\providecommand{\url}[1]{\texttt{#1}}
\providecommand{\urlprefix}{URL }
\providecommand{\doi}[1]{https://doi.org/#1}

\bibitem{pixtral2024}
Agrawal, P., Antoniak, S., Hanna, E.B., Bout, B., Chaplot, D., Lample, G.,
  Mensch, A., Rozière, B., Saulnier, L., Yang, S., et~al.: Pixtral 12b (2024),
  \url{https://arxiv.org/abs/2410.07073}

\bibitem{akiba2019optuna}
Akiba, T., Sano, S., Yanase, T., Ohta, T., Koyama, M.: Optuna: A
  next-generation hyperparameter optimization framework (2019),
  \url{https://arxiv.org/abs/1907.10902}

\bibitem{BATES2025100660}
Bates, A., Vavricka, R., Carleton, S., Shao, R., Pan, C.: Unified modeling
  language code generation from diagram images using multimodal large language
  models. Machine Learning with Applications  \textbf{20},  100660 (2025).
  \doi{https://doi.org/10.1016/j.mlwa.2025.100660},
  \url{https://www.sciencedirect.com/science/article/pii/S266682702500043X}

\bibitem{bengio2009curriculum}
Bengio, Y., Louradour, J., Collobert, R., Weston, J.: Curriculum learning. In:
  Proceedings of the 26th Annual International Conference on Machine Learning.
  p. 41–48. ICML '09, Association for Computing Machinery, New York, NY, USA
  (2009). \doi{10.1145/1553374.1553380},
  \url{https://doi.org/10.1145/1553374.1553380}

\bibitem{bergstra2011hyperparameter}
Bergstra, J., Bardenet, R., Bengio, Y., K\'{e}gl, B.: Algorithms for
  hyper-parameter optimization. In: Shawe-Taylor, J., Zemel, R., Bartlett, P.,
  Pereira, F., Weinberger, K. (eds.) Advances in Neural Information Processing
  Systems. vol.~24. Curran Associates, Inc. (2011),
  \url{https://proceedings.neurips.cc/paper_files/paper/2011/file/86e8f7ab32cfd12577bc2619bc635690-Paper.pdf}

\bibitem{CHEN2022111431}
Chen, F., Zhang, L., Lian, X., Niu, N.: Automatically recognizing the semantic
  elements from uml class diagram images. Journal of Systems and Software
  \textbf{193},  111431 (2022).
  \doi{https://doi.org/10.1016/j.jss.2022.111431},
  \url{https://www.sciencedirect.com/science/article/pii/S0164121222001340}

\bibitem{conrardy2024imageumlresultsimage}
Conrardy, A., Cabot, J.: From image to uml: First results of image based uml
  diagram generation using llms (2024), \url{https://arxiv.org/abs/2404.11376}

\bibitem{faysse2024colpali}
Faysse, M., Sibille, H., Wu, T., Omrani, B., Viaud, G., Hudelot, C., Colombo,
  P.: Colpali: Efficient document retrieval with vision language models (2024),
  \url{https://arxiv.org/abs/2407.01449}

\bibitem{faysse2025colpaliefficientdocumentretrieval}
Faysse, M., Sibille, H., Wu, T., Omrani, B., Viaud, G., Hudelot, C., Colombo,
  P.: Colpali: Efficient document retrieval with vision language models (2025),
  \url{https://arxiv.org/abs/2407.01449}

\bibitem{app11094267}
Gosala, B., Chowdhuri, S.R., Singh, J., Gupta, M., Mishra, A.: Automatic
  classification of uml class diagrams using deep learning technique:
  Convolutional neural network. Applied Sciences  \textbf{11}(9) (2021).
  \doi{10.3390/app11094267}, \url{https://www.mdpi.com/2076-3417/11/9/4267}

\bibitem{han2024parameter}
Han, Z., Gao, C., Liu, J., Zhang, J., Zhang, S.Q.: Parameter-efficient
  fine-tuning for large models: A comprehensive survey. arXiv preprint
  arXiv:2403.14608  (2024)

\bibitem{hu2021loralowrankadaptationlarge}
Hu, E.J., Shen, Y., Wallis, P., Allen-Zhu, Z., Li, Y., Wang, S., Wang, L.,
  Chen, W.: Lora: Low-rank adaptation of large language models (2021),
  \url{https://arxiv.org/abs/2106.09685}

\bibitem{Jamieson2024}
Jamieson, L., Moreno-García, C., Elyan, E.: A review of deep learning methods
  for digitisation of complex documents and engineering diagrams. Artificial
  Intelligence Review  \textbf{57} (05 2024). \doi{10.1007/s10462-024-10779-2}

\bibitem{khattab2020colbertefficienteffectivepassage}
Khattab, O., Zaharia, M.: Colbert: Efficient and effective passage search via
  contextualized late interaction over bert (2020),
  \url{https://arxiv.org/abs/2004.12832}

\bibitem{loshchilov2017decoupled}
Loshchilov, I., Hutter, F.: Decoupled weight decay regularization. arXiv
  preprint arXiv:1711.05101  (2017)

\bibitem{nomic2024vision}
{Nomic AI}: Nomic embed vision: Expanding the nomic latent space (2024),
  \url{https://arxiv.org/abs/2406.18587}

\bibitem{nussbaum2024nomic}
Nussbaum, Z., Morris, J., Duderstadt, B., Mulyar, A.: Nomic embed: Training a
  reproducible long context text embedder (2024),
  \url{https://arxiv.org/abs/2402.01613}

\bibitem{oord2019representationlearningcontrastivepredictive}
van~den Oord, A., Li, Y., Vinyals, O.: Representation learning with contrastive
  predictive coding (2019), \url{https://arxiv.org/abs/1807.03748}

\bibitem{ouyang2026benchmarkingevaluatingvlmssoftware}
Ouyang, S., Zhang, J.M., Gong, J., Jahangirova, G., Mousavi, M.R., Johns, J.,
  Lee, B.S., Ziolkowski, A., Virginas, B., Noppen, J.: Benchmarking and
  evaluating vlms for software architecture diagram understanding (2026),
  \url{https://arxiv.org/abs/2604.04009}

\bibitem{radford2021clip}
Radford, A., Kim, J., Hallacy, C., Ramesh, A., Goh, G., Agarwal, S., et~al.:
  Learning transferable visual models from natural language supervision. In:
  International Conference on Machine Learning (ICML) (2021),
  \url{https://arxiv.org/abs/2103.00020}

\bibitem{rahmanzadehgervi2025visionlanguagemodelsblind}
Rahmanzadehgervi, P., Bolton, L., Taesiri, M.R., Nguyen, A.T.: Vision language
  models are blind: Failing to translate detailed visual features into words
  (2025), \url{https://arxiv.org/abs/2407.06581}

\bibitem{ranjani2025measuring}
Ranjani, H., Prabhudesai, R.: Measuring visual understanding in telecom domain:
  Performance metrics for image-to-uml conversion using vlms (2025),
  \url{https://arxiv.org/abs/2509.11667}

\bibitem{rusak2025infonceidentifyinggaptheory}
Rusak, E., Reizinger, P., Juhos, A., Bringmann, O., Zimmermann, R.S., Brendel,
  W.: Infonce: Identifying the gap between theory and practice (2025),
  \url{https://arxiv.org/abs/2407.00143}

\bibitem{santhanam2022colbertv2}
Santhanam, K., Khattab, O., Saad-Falcon, J., Potts, C., Zaharia, M.: Colbertv2:
  Effective and efficient retrieval via lightweight late interaction (2022),
  \url{https://arxiv.org/abs/2112.01488}

\bibitem{Sasaki_2025}
Sasaki, H.: Structure-aware contrastive learning for diagram understanding of
  multimodal models. In: 2025 IEEE/CVF International Conference on Computer
  Vision Workshops (ICCVW). p. 7513–7522. IEEE (Oct 2025).
  \doi{10.1109/iccvw69036.2025.00774},
  \url{http://dx.doi.org/10.1109/ICCVW69036.2025.00774}

\bibitem{soman2025graphbasedapproachmultimodalquestion}
Soman, S., Ranjani, H.G., Roychowdhury, S., Sastry, V.D.S.N., Jain, A.,
  Gangrade, P., Khan, A.: A graph-based approach for multi-modal question
  answering from flowcharts in telecom documents (2025),
  \url{https://arxiv.org/abs/2507.22938}

\end{thebibliography}
